\documentclass{article}

\usepackage{arxiv}               

\usepackage[utf8]{inputenc}      
\usepackage[T1]{fontenc}         
\usepackage{hyperref}            
\usepackage{url}                 
\usepackage{booktabs}            
\usepackage{longtable}           
\usepackage{amsfonts}            
\usepackage{amsmath}             
\usepackage{amssymb}             
\usepackage{nicefrac}            
\usepackage{microtype}           
\usepackage{graphicx}            
\usepackage{tikz}                
\usetikzlibrary{positioning,arrows.meta}
\usepackage{natbib}              
\usepackage{doi}                 
\usepackage{xcolor}              

\newif\ifanonymous
\anonymousfalse

\title{ViCoBench: A Routing Benchmark for Commercial Video Generation and Editing Built on Large-Scale Real-World Production Data}

\ifanonymous
\author{Anonymous}
\else
\author{
  Deng WeiJian\thanks{Deng WeiJian and Wei MingKang contributed equally.}\thanks{Correspondence: dengweijian@kuaizi.ai}, Wei MingKang\footnotemark[1], Chen WanFeng, Chen Long \\
  KUAIZI TECHNOLOGIES
}
\fi

\renewcommand{\shorttitle}{ViCoBench: A Routing Benchmark for Commercial Video Generation}

\hypersetup{
  pdftitle={ViCoBench: A Routing Benchmark for Commercial Video Generation and Editing Built on Large-Scale Real-World Production Data},
  pdfauthor={\ifanonymous Anonymous\else Deng WeiJian, Wei MingKang, Chen WanFeng, Chen Long\fi},
  pdfkeywords={video generation, benchmark, human preference alignment, VLM-as-judge, production tasks, capability map},
}

\begin{document}
\maketitle

\begin{abstract}
Video generation models are proliferating and are being deployed at scale for commercial video production, with more models now reaching state-of-the-art quality. Evaluation practice has not kept pace: operator-based benchmarks are increasingly saturated, and both they and the public arenas score cases authored to probe specific capabilities rather than sampled from production traffic, in volumes too small for per-scenario conclusions. We argue that what is missing is a benchmark that is simultaneously \emph{non-saturated}, \emph{comprehensive in case coverage}, \emph{reproducible}, and \emph{production-relevant}. We present ViCoBench, which measures commercial video generation capability as a capability map over 36+ industries and 180+ application scenarios, mined from more than ten million real production tasks. Every case is scored against 31 static, evidence-carrying questions --- 22 generation and 9 editing dimensions --- by three different video-language models, and every verdict carries timecoded evidence, so the scoring is auditable rather than merely assertable. We specify four annotation-free checks of the judges, together with a human paired-comparison protocol on a 275-case cross-model set and three alignment metrics: score-gap direction consistency ($w_g$), high-score inflation ($q_k$), and task-achievement human--machine deviation ($b_m$). Our deliverable is deliberately not a leaderboard but a capability map with per-scenario achievement rates. The current snapshot of seven models already shows why: the best-performing model changes with the application scenario, with the industry, and with the task-demand tier --- a structure no single ranking can carry.
\end{abstract}

\keywords{video generation \and benchmark \and human preference alignment \and VLM-as-judge \and production tasks \and capability map}

\section{Introduction}
\label{sec:intro}

Large all-modal video generation models are advancing rapidly. They are being applied, at ever larger scale, to video production tasks across industries worldwide, and an increasing number of models now reach state-of-the-art quality. As deployment widens, the question that matters commercially is no longer only ``which model is best on average,'' but ``which model should \emph{this} industry, \emph{this} application scenario, use.'' Existing benchmarks do not answer it.

We see a specific gap. A benchmark that can guide production must satisfy four properties at once: (i) it must be \emph{non-saturated}, so that differences between strong models remain measurable; (ii) it must achieve \emph{comprehensive case coverage}, so that conclusions rest on enough real cases across the scenarios production actually runs; (iii) it must be \emph{reproducible}, so that different parties obtain the same verdicts on the same cases; and (iv) it must be \emph{production-relevant}, i.e., its deliverables must translate into deployment decisions. To our knowledge, no existing public benchmark combines all four --- and each property is attested independently by the evaluation literature itself.

On saturation, the authors of VBench~2.0 state that ``many aspects of superficial faithfulness are now approaching saturation'' \citep{vbench2}. On case coverage, the public video arenas run on 12 tasks \citep{openrouter}, or on 1,000 prompts ``sampled evenly across use case and capability'' with per-category leaderboards ``published once the category has enough votes'' --- a threshold that is not disclosed \citep{aa}. On reproducibility, the released scoring pipelines are partial: TDVE-Assessor ships a fraction of its pretrained weights and defers the rest \citep{tdve}; sub-questions in several VBench~2.0 dimensions are generated per case from templates that are not published verbatim \citep{vbench2}; and several editing benchmarks release code with no license at all \citep{editeval}. On production relevance, the largest arena derives its use-case taxonomy from ``our analysis of how consumers and enterprises are adopting text to video generation'' and writes ``prompts to separate frontier video models'' \citep{aa} --- an analysis of adoption plus a prompt set designed for model separation, rather than the production distribution itself.

That the premise is shared makes the gap sharper, not smaller. Artificial Analysis states it directly: ``Text to video models vary in capability across use cases \ldots{} The model a studio chooses for a brand film is not necessarily the one a product team chooses for UI motion demos'' \citep{aa}. We agree, and we measure it at a scale and a resolution that a 1,000-prompt arena cannot.

This paper presents ViCoBench, which closes all four. Its taxonomy is mined rather than authored: 11 major and 130+ minor application-scenario categories, combining into 180+ capability-requirement label sets across 36+ industries, are recovered by unsupervised clustering of more than ten million real production tasks from a platform that processes hundreds of thousands of tasks per day --- so the benchmark's structure \emph{is} the production distribution. Cases are drawn per deployed model by reservoir sampling with uniform probability, about 15,000 per model before entering the pipeline and growing continuously, so that a single model's case pool is an order of magnitude larger than an entire public arena. Each case is tagged with its industry and application scenario and scored against 31 static scoring questions --- 22 generation and 9 editing dimensions --- by three different video-language models (VLMs); every verdict must carry timecoded evidence, so any score can be audited rather than trusted.
The judges' validity rests on four checks that need no new annotation, specified in Section~\ref{sec:alignment}: damaging a scored video in one controlled way and testing that the right dimension moves, measuring agreement among the three judges, testing whether a judge favours models from its own vendor family, and scoring editing videos that other groups have already annotated by hand. Human paired-comparison validation on a 275-case cross-model set fully crossed with seven models, three annotators per pair, with machine scores, model names and judge identities withheld, is specified in full and under way. The deliverable is task achievement conditioned on industry, application scenario and task-demand tier, not a leaderboard.

Our contributions are:
\begin{enumerate}
  \item \textbf{The first capability taxonomy of video generation mined from production at scale.} 11 major and 130+ minor application-scenario categories, combining into 180+ capability-requirement label sets across 36+ industries, recovered by unsupervised clustering of more than ten million real production tasks. Prior taxonomies are authored --- from an analysis of adoption \citep{aa} or from a fixed dimension list \citep{vbench2}; ours is the production distribution itself.
  \item \textbf{A scoring protocol whose every verdict is auditable.} 31 static, evidence-carrying questions --- 22 generation dimensions in six groups (instruction and structure, identity and assets, space and environment, structure and physics, time and motion, voice and performance) and 9 editing dimensions; each verdict carries timecoded evidence, a precision flag, the concrete fact observed, and the prompt fragment or reference asset that grounds it, so a third party can check why a video scored 4 rather than 5 instead of trusting an aggregate.
  \item \textbf{Case volume one to three orders of magnitude beyond the public arenas.} 15,700 to 30,300 uniformly reservoir-sampled cases per deployed model, against 12 tasks \citep{openrouter} or 1,000 prompts \citep{aa} for an entire arena --- plus a 275-case cross-model set fully crossed with seven state-of-the-art models, three annotators per pair, blind to machine scores, model names, and judge identities. Both datasets are machine-scored end to end, so results are reproducible by all parties.
  \item \textbf{A deliverable that answers the production question.} Task achievement conditioned on industry, application scenario and task-demand tier --- not a leaderboard. The current snapshot already shows why: across the scenario pairs, the industries and the tier cells no model ranks first everywhere, and the model that ranks first on a scenario in one industry is not the model that ranks first on it in the next.
\end{enumerate}

Two design choices support these. Every case is judged by three different VLMs rather than by three methods on one VLM backbone, since complementary methods that share a backbone leave that backbone's bias in place \citep{vbench2}.
And the human validation uses three estimands rather than a win-ratio correlation, because a judge that inflates every model's scores by the same margin leaves every win ratio --- and therefore the correlation --- unchanged, while the achievement rates that production decisions depend on are systematically inflated; the protocol is fixed now so that the annotation measures the right quantity when it lands.

\section{Related Work}
\label{sec:related}

We surveyed 38 video-generation benchmarks whose code repositories we verified as reachable, released between March 2025 and December 2026, together with the two public arenas, and classify them along three axes: what produces the score, which capabilities the score can express, and how many cases stand behind it. The axes are not independent --- the choice of scoring mechanism determines the other two, and it is the mechanism, not the dimension list, that decides whether a benchmark can serve production.

\subsection{The Evaluation-Method Spectrum}
\label{sec:related-method}

VBench established the paradigm of dimension-wise, automatic evaluation of text-to-video models, and VBench~2.0 extends it toward intrinsic faithfulness --- human fidelity, controllability, creativity, physics, and commonsense --- integrating VLM/LLM judges and specialized anomaly detectors, with extensive human annotation to align the evaluation with human judgment \citep{vbench,vbench2}. EvalCrafter, FETV, T2V-CompBench and ChronoMagic-Bench consolidated the recipe \citep{evalcrafter,fetv,t2vcompbench,chronomagic}, and the two years since re-targeted it rather than replaced it: physics and world knowledge \citep{videophy2,morpheus,phyworldbench,physvidbench,pvbench,wmlephysics,moreset}, multi-shot and long-form structure \citep{msavbench,videoweaver,vahbench}, human motion and animation \citep{wyd,vmbench,humanscore,animationbench}, aesthetics \citep{vgabench,vgabenchv2}, scientific and reasoning-intensive generation \citep{scivbench,vgibench,vbvr}, subject-reference and proxy-guided generation \citep{opens2v,proxygenbench}, large-scale human-annotated preference \citep{love}, and code-driven or agentic production \citep{code2video,vibevideobench,studiobench,videogeneval}. The targets moved; the machinery did not.

Behind these surface differences the field uses eight scoring mechanisms, and each carries a structural consequence (Table~\ref{tab:methods}). Deterministic operators --- optical flow, DINO/CLIP similarity, trajectory alignment, audio-sync scores --- dominate: 18 of the 38 rely on them, from trajectory-level physics alignment \citep{morpheus,wmlephysics} and skeletal biomechanics \citep{humanscore} to DINOv3-based removal checks \citep{objectwiper}, audio-visual synchrony scores \citep{javisdit}, and world-generation metrics \citep{worldscore,svi}. They are cheap and reproducible when the operator ships, which is why they also saturate first: VBench~2.0 itself reports that ``many aspects of superficial faithfulness are now approaching saturation'' and adds intrinsic dimensions --- anatomy, physics, commonsense --- precisely because the older ones no longer separate strong systems \citep{vbench2}. A static rubric scored by a VLM judge is the only mechanism whose protocol \emph{is} its published question text: any party can re-run the same questions on the same cases and compare verdicts. It is the mechanism behind the editing benchmarks that score fixed criteria \citep{five,editboard,ivebench,unieditbench,vefxbench,omnieditbench}, the multi-granular audio-visual rubric \citep{avgenbench}, and the topic-level rubrics of \citep{phyworldbench,worldjen,scivbench,animationbench}. Per-case generated questions break that property, because reproducing a score requires first reproducing the question-generation chain --- VBench~2.0 generates sub-questions per case for several dimensions from templates it does not publish verbatim \citep{vbench2}, and Video-Bench's Chain-of-Query does the same \citep{videobench}. Learned assessors break it differently: they require weights, and TDVE-Assessor ships only the video-quality head, deferring the editing-alignment and structural-consistency heads \citep{tdve}.

\begin{table}[t]
  \caption{The evaluation-method spectrum across the 38 surveyed benchmarks and the two public arenas. ``Reproducible'' asks whether a third party can re-derive the same verdicts on the same cases. The mechanism determines the four properties of Section~\ref{sec:intro}, which is why ViCoBench adopts the static-rubric mechanism and adds the two things that mechanism lacks --- three judging subjects instead of one, and human validation of the judges.}
  \label{tab:methods}
  \centering
  \small
  \setlength{\tabcolsep}{4pt}
  \begin{tabular}{@{}p{0.205\textwidth}p{0.05\textwidth}p{0.285\textwidth}p{0.145\textwidth}p{0.185\textwidth}@{}}
    \toprule
    Scoring mechanism & $n$ & What produces the score & Reproducible & Why it fails production \\
    \midrule
    Deterministic operators & 18 & Optical flow, DINO/CLIP similarity, trajectory alignment, audio sync & Yes, if the operator ships & Saturates first; expresses no semantics \\
    Static rubric + VLM judge & 7 & Fixed, published question texts scored 1--5 & Yes --- the question text is the protocol & Single judge backbone; leniency unmeasured \\
    Per-case generated questions & 2 & Judge writes case-specific sub-questions, then answers them & No --- requires reproducing the generation chain & Same, plus an unpinned question set \\
    Learned assessor & 2 & Trained quality or reward model & No --- requires weights & Weights partially withheld \\
    Specialized detectors & 1 & Anomaly / artifact detectors, expert models & Yes, if shipped & Narrow by construction \\
    Human rating & 5 & Annotators score videos directly & No --- the pool cannot be re-run & Small $n$; expensive \\
    Human pairwise / Elo & 2 & Bradley--Terry over pairwise votes & No --- no agreement reported, pool undisclosed & One scalar; no scenario view \\
    Agent / workflow harness & 2 & Agent trajectory plus final artifact & Partly & Evaluates the harness, not the model \\
    \midrule
    \textbf{ViCoBench} & --- & Static rubric, three VLM judges, evidence-carrying verdicts & \textbf{Yes} & \textbf{---} \\
    \bottomrule
  \end{tabular}
\end{table}

\subsection{Capability Coverage and Case Scale}
\label{sec:related-coverage}

A benchmark can only answer questions its dimensions can express. Table~\ref{tab:coverage} reads the surveyed benchmarks against the capability axes that commercial video production actually exercises. Audio is covered by 5 of the 38 \citep{avgenbench,javisdit,msavbench,studiobench,vibevideobench}, editing by 6 \citep{five,objectwiper,tdve,code2video,studiobench,editeval}, and creativity --- which VBench~2.0 makes a first-class dimension and ViCoBench does not measure --- by 7 \citep{animationbench,ipvbench,studiobench,vahbench,vgabench,vgabenchv2,vbench2}. No surveyed benchmark conditions its results on industry.

\begin{figure}[htbp]
  \centering
  \includegraphics[width=\textwidth]{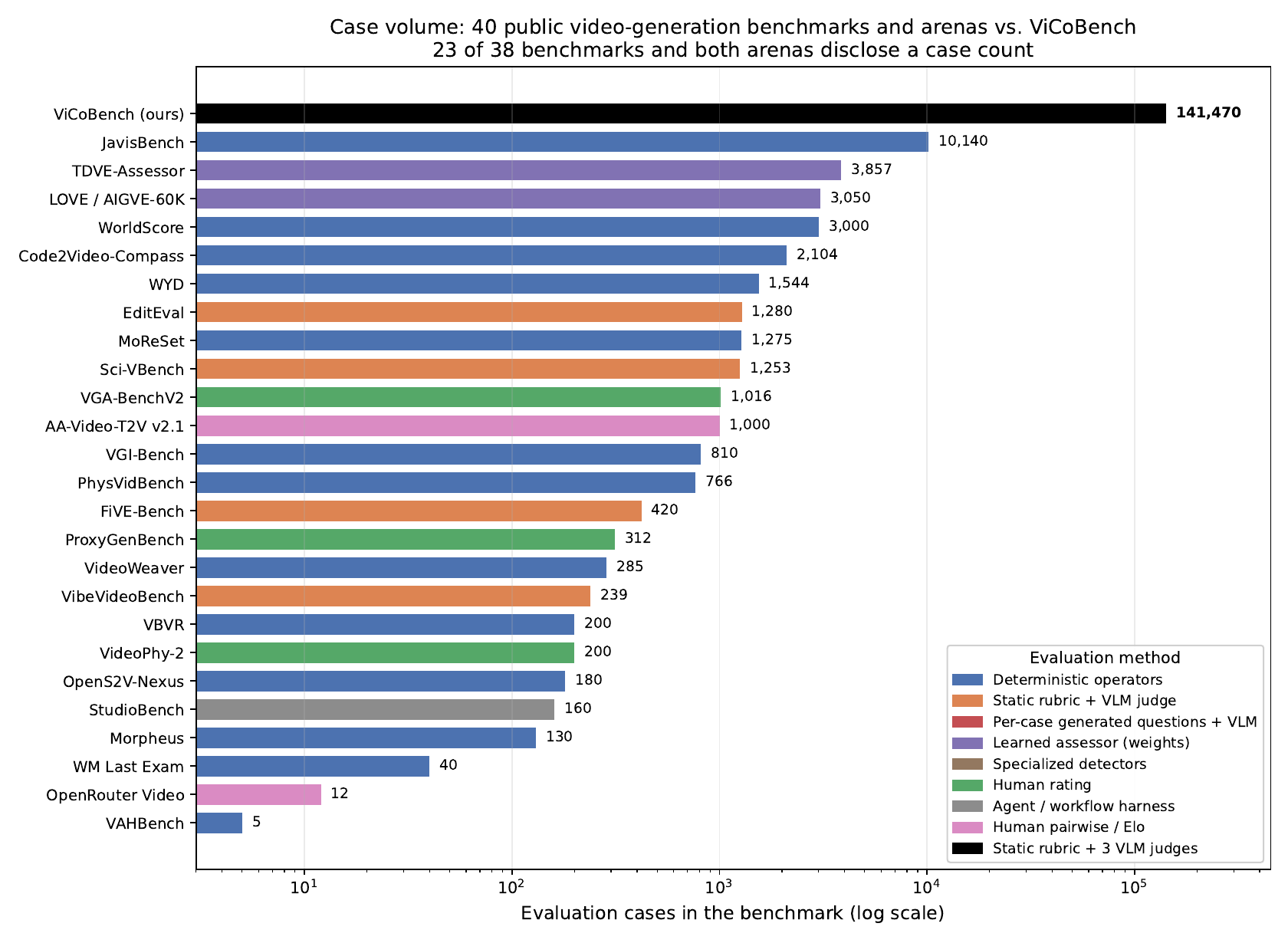}
  \caption{Case volume of the 40 surveyed public benchmarks and arenas against ViCoBench, coloured by scoring mechanism. 23 of the 38 benchmarks and both arenas disclose a case count. ViCoBench's case pool is the current snapshot of a growing one; Table~\ref{tab:models} gives its size.}
  \label{fig:scale}
\end{figure}

\begin{figure}[htbp]
  \centering
  \includegraphics[width=\textwidth]{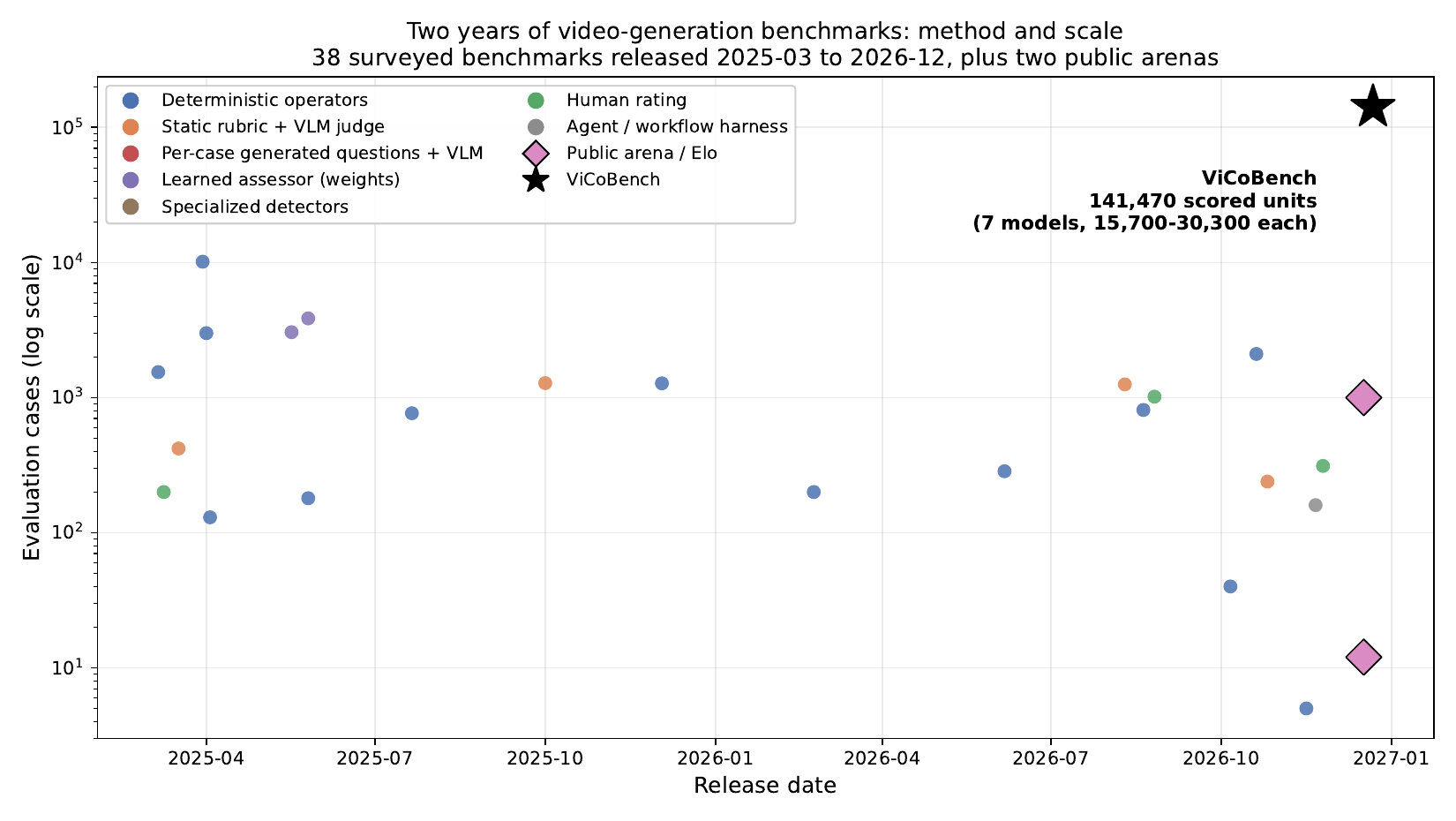}
  \caption{Method and scale over time: the 23 surveyed benchmarks that disclose a case count, the two public arenas, and ViCoBench. Operator-based evaluation dominates throughout; the largest disclosed case count, 10,140, belongs to a benchmark from the first month of the window, and the largest released two years later has 2,104.}
  \label{fig:timeline}
\end{figure}

Scale is the second axis, and it separates the field more sharply than method does (Figure~\ref{fig:scale}). Among the 23 benchmarks that disclose a case count, the median is 766 and the largest is JavisBench's 10,140 videos \citep{javisdit}; the two public arenas run on 12 tasks \citep{openrouter} and 1,000 prompts \citep{aa} respectively. Figure~\ref{fig:timeline} places method and scale against time: two years of work, no movement toward production scale.

\begin{table}[t]
  \caption{Capability coverage and provenance of the taxonomy. ``Source of the taxonomy'' distinguishes a dimension list fixed by the authors, a taxonomy authored from an analysis of adoption, and one mined from the production task distribution. ViCoBench is the only entry that combines audio, editing, a mined industry/scenario layer, and per-score evidence.}
  \label{tab:coverage}
  \centering
  \small
  \setlength{\tabcolsep}{3pt}
  \begin{tabular}{@{}p{0.18\textwidth}p{0.075\textwidth}p{0.075\textwidth}p{0.075\textwidth}p{0.195\textwidth}p{0.145\textwidth}p{0.095\textwidth}@{}}
    \toprule
    Benchmark & Audio & Editing & Creative & Industry / scenario layer & Source of the taxonomy & Per-score evidence \\
    \midrule
    VBench \citep{vbench} & --- & --- & --- & --- & fixed dimension list & --- \\
    VBench~2.0 \citep{vbench2} & --- & --- & \checkmark & --- & fixed dimension list & --- \\
    38 surveyed benchmarks (incl.\ VBench 2.0) & 5/38 & 6/38 & 7/38 & 0/38 & --- & 0/38 \\
    OpenRouter Video \citep{openrouter} & --- & --- & --- & --- & 12 hand-written tasks & --- \\
    AA-Video T2V / I2V / Editing \citep{aa} & \checkmark & \checkmark & --- & 10 use cases, 12 editing capabilities & ``grounded in our analysis'' & --- \\
    \midrule
    \textbf{ViCoBench} & \checkmark & \checkmark & --- & \textbf{36+ industries $\times$ 180+ application scenarios} & \textbf{mined from more than ten million production tasks} & \checkmark \\
    \bottomrule
  \end{tabular}
\end{table}

\subsection{Arena- and Elo-Style Evaluation}
\label{sec:related-arena}

Arena-style evaluation shows the same prompt to two different models and asks humans which output is better, aggregating choices into Elo ratings. It has a real strength: it directly samples human preference, and the largest arena states the production premise correctly --- ``Text to video models vary in capability across use cases'' \citep{aa}. Its limits are structural. \emph{Case volume}: the public video arenas run on 12 tasks \citep{openrouter}, or on 1,000 prompts ``sampled evenly across use case and capability'' with per-category leaderboards ``published once the category has enough votes'' --- a threshold that is not disclosed \citep{aa}. \emph{Prompts are discriminative, not representative}: the largest arena writes ``prompts to separate frontier video models'' and retires them once they ``no longer separate models'' \citep{aa}, so its prompt set is maintained to maximize separation at the frontier --- the opposite of sampling what production actually runs. \emph{Judgment is not auditable}: the same arena discloses its rating model (Bradley--Terry), its anchor, its engagement gate, its quality-control questions, and its loudness normalization, yet reports no inter-annotator agreement and does not disclose the size of its evaluator pool. \emph{No production guidance}: a blind left--right Elo says nothing about which model a given industry or application scenario should deploy.

Two counterexamples from our production environment make the last point concrete. First, the video editing capability of wan3.0 substantially exceeds that of the seedance family, yet in nearly every Elo ranking wan3.0 trails seedance models. Second, for production tasks on short clips (under 15\,s), the quality of H3 substantially exceeds what its arena-Elo standing would suggest. A single ranking simply cannot represent capability structure of this kind; the right deliverable is a map over industries and application scenarios.

\section{The ViCoBench Suite}
\label{sec:suite}

\subsection{Evaluation Dimensions and Scoring Protocol}
\label{sec:dims}

\paragraph{Static scoring questions.}
ViCoBench scores each case against a fixed questionnaire of 31 static questions on a 1--5 achievement scale: 22 generation and 9 editing dimensions. The 31 question texts are fixed verbatim in the questionnaire definition; whether a dimension applies to a given case is decided by the case's labels (Section~\ref{sec:data}), and only applicable dimensions are scored. Because the question texts are static and public, any party can re-run the same evaluation and compare verdicts --- reproducibility is a property of the protocol itself, not of a particular run.

\paragraph{Verdicts, not bare scores.}
The output of scoring is a judgment record. For each dimension, the judge emits:
\begin{itemize}
  \item \textbf{score}: an integer on the 1--5 achievement scale, or \texttt{null};
  \item \textbf{state}: \emph{pending confirmation} or \emph{insufficient evidence} --- in these states the dimension contributes no score and is excluded from the denominator, with the reason recorded in the note;
  \item \textbf{evidence}: a list of observations, each with start and end timecodes in seconds (one decimal), a precision flag (\emph{observed} or \emph{sampled}), a statement of the concrete fact seen or heard (\emph{what}), and a reference to the prompt fragment or reference asset that grounds it (\emph{ref}, e.g., an image asset cited in the task);
  \item \textbf{linked}: dimension codes of dimensions implicated by the same observable fact --- one observable fact only affects its primary dimension and is never penalized twice;
  \item \textbf{note}: free-form justification.
\end{itemize}

\paragraph{The 1--5 achievement rubric.}
The 1--5 achievement scale is anchored as follows. \textbf{5}, fully achieved: all requirements are executed, each with positive evidence, and no identifiable flaw. \textbf{4}, mostly achieved: the essential requirements are satisfied, with only minor blemishes that become noticeable only under paused, magnified inspection. \textbf{3}, basically achieved: the main requirements hold, but with deficiencies identifiable by eye or ear. \textbf{2}, partially achieved: only secondary requirements are met. \textbf{1}, not achieved. Two hard constraints discipline the scale: a 5 requires a positive observation --- ``no problem observed'' is never a 5 --- and any score of 3 or below must cite the concrete deficiency fact and its timecode. Verifiability is thus carried by the evidence inside each verdict, rather than by auxiliary sub-questions.

\paragraph{Prompt assembly.}
The scoring prompt is assembled at run time from a fixed template with six slots --- the user prompt, the generation parameters, the reference-asset table, the dimensions applicable to the case, the requested duration, and the 31 dimension questions (code, name, and question text) --- filled by a single-pass substitution. A single pass is deliberate: user prompts are arbitrary text that may itself contain marker-like substrings, and a single pass guarantees that user text cannot re-trigger slot expansion.

\paragraph{Applicability and emphasis.}
Two notions are kept distinct. A dimension is \emph{applicable} when the case involves it; applicability comes from the dimension-applicability votes, taken as a union across judges rather than by majority vote. An \emph{emphasis} dimension is one the task's fine cell directly targets; emphasis is a weight, not a status, and it is fixed by the cell mapping below rather than decided by the judges.

\paragraph{Weighted total.}
Let $s_d \in \{1,\dots,5\}$ be the score of an applicable dimension $d$ and $\omega_d \in \{1,2\}$ its weight. The weighted total is
\begin{equation}
T \;=\; \frac{\sum_{d} \omega_d\, s_d}{\sum_{d} \omega_d} \times 20 ,
\label{eq:weighted-total}
\end{equation}
where inapplicable dimensions and exception states enter neither the numerator nor the denominator --- they are marked N/A, never scored zero. The same formula applies whether one or several fine cells are hit, and each dimension enters exactly once. Scores range over 20--100 and are reported to one decimal. The scheme is explicit that scores are comparable only under the same case and the same scoring configuration, and that cross-case aggregation must compare candidates on a common case set rather than stitching scattered results into a model leaderboard.

\paragraph{Where the weights come from.}
Emphasis is authored per scenario, not estimated: each of the 130+ fine cells across 11 requirement families names the dimensions its tasks directly target, and one family-level rule covers pixel editing. A dimension that several hit cells all emphasize still carries weight 2 --- union, not accumulation --- and a conditional cell takes effect only when the case triggers its requirement. Among the editing dimensions only editing accuracy is ever emphasized, and nine dimensions are emphasized by no cell at all, so they carry weight 1 in every case; a case that hits no cell falls back to equal weights. The $2{:}1$ ratio follows the convention of the scoring scheme we build on.

\paragraph{Task achievement.}
A weighted total alone can be cleared while the capability the task actually targets is missing, so achievement is a joint criterion: the weighted total must reach 90 --- equivalently a weighted mean of at least 4.5 on the 1--5 scale --- \emph{and} every emphasis dimension must be scored at least 4. A case that clears the total but misses a single emphasis dimension does not count as achieved. The benchmark's primary deliverables follow directly: task achievement rates conditioned on industry and on application scenario, --- views that a production decision can act on.

\paragraph{Three different VLM judges.}
Every case is scored by three different VLMs, so that no single judge's cognitive bias decides a verdict. Votes are aggregated in one place: each judge contributes its latest attempt; when exception states reach a majority the dimension is treated as an exception and leaves the denominator, and otherwise the score votes (codes 11--15, with score $=$ code $-$ 10) are combined by median. All three judges must return a verdict for a unit to count; a unit any of them refuses fails rather than being scored by a subset. Varying the judging subject, together with the human validation of Section~\ref{sec:annotation}, is the two-legged robustness argument of ViCoBench: prior work typically varies the evaluation \emph{method} while keeping a single judge backbone (VBench~2.0's complementary methods both default to LLaVA-Video-7B as the VLM backbone, with anomaly specialists added for particular dimensions), which leaves the backbone's bias untouched; we instead vary the judge itself and then measure the residual disagreement against humans.

\subsection{Data}
\label{sec:data}

\paragraph{Production task stream.}
ViCoBench is grounded in the production task stream of a large-scale commercial video production platform, which produces hundreds of thousands of video production tasks per day and covers nearly all industries and all common types of video content production --- from UGC and PGC to TVC, feed ads, and short drama --- across durations and reference-asset types. We have accumulated more than ten million real production tasks, the raw material of the benchmark.

\paragraph{Production-sampled dataset.}
Strict cross-model comparison at equal depth is expensive, so strictly paired human evaluation necessarily operates on few cases; our position is that existing public arenas and public benchmarks lack production guidance precisely because their case counts are too small. We therefore evaluate at scale: for every model deployed in production, cases are drawn by \emph{reservoir sampling with uniform probability}; once a model has accumulated about 15,000 sampled cases it enters the evaluation pipeline, and the per-model case pools keep growing as production continues. The production-sampled dataset thus tracks the capability boundary of deployed models on real, current tasks.

\paragraph{Label mining and labeling.}
We obtain the application-scenario taxonomy by agentic, label-free mining over the production-sampled dataset \citep{agenticclustering,tdrcluster}, which recovers both the industry distribution of production tasks and its fine-grained application scenarios. From more than ten million real production tasks this yields 11 major and 130+ minor application-scenario categories --- video editing, talking-head delivery, camera movement, aesthetics, multimodal-reference production and the rest --- which combine into 180+ capability-requirement label sets. Labeling then assigns every case its industry, its application scenario, and the capability dimensions applicable to it, which drives both applicability in scoring (Section~\ref{sec:dims}) and the weighted aggregation.

\paragraph{Cross-model validation set.}
275 cases covering all 31 dimensions, crossed with seven state-of-the-art video generation models --- sd25, sd20, wan3.0, kling-4, magi-2, happywan, and H3 --- form the cross-model validation set used to validate the judges (Section~\ref{sec:annotation}).

\paragraph{Models are not asked for the same work.}
A production-sampled dataset inherits the platform's routing, and the platform routes by what a model can accept. The reference assets each model's cases actually carry therefore differ by an order of magnitude --- kling-4 draws most of its cases from work with no reference asset at all, H3 from a little over half, and happywan, sd20, sd25 and wan3.0 from almost none --- and so does the output length, where two models produce nothing beyond 15\,s while another reaches 45\,s. Table~\ref{tab:models} gives the input and output limits each model was given and produced.

What a case carries decides which task it is. No reference asset is T2V; reference images make it I2V; a free combination of images, video clips and audio clips is the omni-reference case this benchmark is built on, and the dominant mode of commercial production work. A reference video does not by itself make a case an editing task --- the video may be the material to edit or a reference for subject, scene or motion --- which is why editing is identified by the editing dimensions of Section~\ref{sec:dims} rather than by what the case carries. A model's standing on one of these tasks is not its standing on another, and a pooled mean over a model's own case mix measures that mix as much as the model. Every comparison in Section~\ref{sec:tiers} is therefore made inside a task-demand tier, where the models compared were asked for the same thing.

\begin{table}[htbp]
  \caption{The input--output limits each model was given and produced in this snapshot. \emph{Units} is the model's scored units. The four \emph{reference assets (max)} columns are the largest case it was given, by asset type and in total. \emph{Output length} is the generated video, median and maximum. This is what production \emph{exercised}, not a published interface limit: five of the seven models were given almost nothing above ten reference assets, so the upper tier is in practice a two-model tier. Omni reference, in which a model takes a free combination of reference images, video clips and audio clips, is the dominant mode of commercial production work, which is what makes these limits a capability rather than a footnote.}
  \label{tab:models}
  \centering
  \small
  \begin{tabular}{@{}lrrrrrrr@{}}
    \toprule
    & & \multicolumn{4}{c}{reference assets (max)} & \multicolumn{2}{c}{output length} \\
    \cmidrule(lr){3-6}\cmidrule(lr){7-8}
    Model & Units & images & videos & audios & total & median & max \\
    \midrule
    H3       & 19,133 &  9 &  3 & 3 & 13 & 12.3\,s & 15.1\,s \\
    kling-4  & 18,419 & 10 &  3 & 3 & 13 &  5.0\,s & 30.0\,s \\
    magi-2   & 19,101 & 10 &  5 & 5 & 20 & 19.3\,s & 30.2\,s \\
    happywan & 30,325 & \textbf{50} & \textbf{10} & \textbf{9} & \textbf{50} & 10.0\,s & \textbf{45.0\,s} \\
    sd20     & 15,716 &  9 &  3 & 3 & 12 & 12.1\,s & 15.1\,s \\
    wan3.0   & 18,748 & 10 &  3 & 4 & 14 & 14.0\,s & 30.0\,s \\
    sd25     & 20,028 & \textbf{30} & \textbf{6} & \textbf{6} & \textbf{31} & 12.1\,s & 30.1\,s \\
    \midrule
    \multicolumn{2}{l}{Total} & \multicolumn{6}{l}{141,470 scored units} \\
    \bottomrule
  \end{tabular}
\end{table}

\subsection{Human Preference Annotation}
\label{sec:annotation}

Each of the 275 validation cases is generated by all seven models in the validation set in a fully crossed design. Every dimension has at least 31 applicable cases; for each dimension, 31 applicable cases are sampled for annotation. Pairing the seven systems per case and per dimension yields $31 \times 31 \times \binom{7}{2} = 20{,}181$ candidate paired comparisons. Each card asks the annotator exactly three questions:
\begin{enumerate}
  \item which side better matches the task intent, with an explicit ``about equal'' option;
  \item whether the left video has an obvious problem;
  \item whether the right video has an obvious problem.
\end{enumerate}
Machine scores, model identities, and judge identities never appear on the annotation panel, so the annotation cannot anchor on anything but the videos themselves. These paired-comparison annotations feed the three validation metrics defined in Section~\ref{sec:alignment}. We say \emph{validation} rather than calibration deliberately: the annotations certify the judges --- whether their score gaps and their high scores track human judgement --- but they are not fed back to remap scores or to revise question texts.

\section{Experiments}
\label{sec:exp}

\subsection{Models}
\label{sec:models}

The snapshot evaluates seven models: H3, kling-4, magi-2, happywan, sd20, wan3.0, and sd25; Table~\ref{tab:models} gives the scored units each contributes.

The protocol of Section~\ref{sec:suite} scores every case with three judges, and every number reported here is the median of the three, so that no cell in any table or figure mixes judging subjects. The agreement among the judges is what Section~\ref{sec:alignment} specifies next.

Every scored case is measured in the same generation mode --- omni reference, in which the model takes a free combination of reference images, audio clips and video clips and generates from them. Several of these models also offer editing, expansion and other task modes; those are outside this snapshot, so no model is credited for a mode another model was never asked to run.

\subsection{Results}
\label{sec:results}

ViCoBench reports no overall comparison. A deployment decision is conditioned on two things --- which scenario the work falls in, and whether the model can take the job at all --- and an average over everything hides both. What follows is therefore organised by the task-demand tier the task demands: a tier is anchored to what a model can or cannot do, and inside a tier the models compared were asked for the same thing. Every number inside a tier is an achievement rate, and each figure adds the list price that achievement is bought at. No capability profile is drawn: a mean score per dimension tells a deployment decision nothing that an achievement rate does not, and it invites the ranking this benchmark does not publish.

\subsection{Achievement by Task-Demand Tier}
\label{sec:tiers}

\paragraph{Why the tiers are cut at capability limits.}
A tier has to be anchored to something a model can or cannot do, or it separates case mix from capability and reports the mix. Two limits are visible in the snapshot. Ten total reference assets is where five of the seven models effectively stop: H3, kling-4, sd20, wan3.0 and magi-2 were given almost none of their work above it, while happywan and sd25 were given a small but real share. Fifteen seconds is where two models stop outright: H3 and sd20 produce nothing longer than 15.1\,s, so the tier above it is a comparison among the five that can. A quantile cut --- the median of two reference assets, say --- would have split every model's pool roughly in half and reported the mix. The cost of anchoring to limits is that the upper tiers are thin, and that thinness is itself a finding: it says which work only some models can be given at all.

\begin{figure}[htbp]
  \centering
  \includegraphics[width=\textwidth]{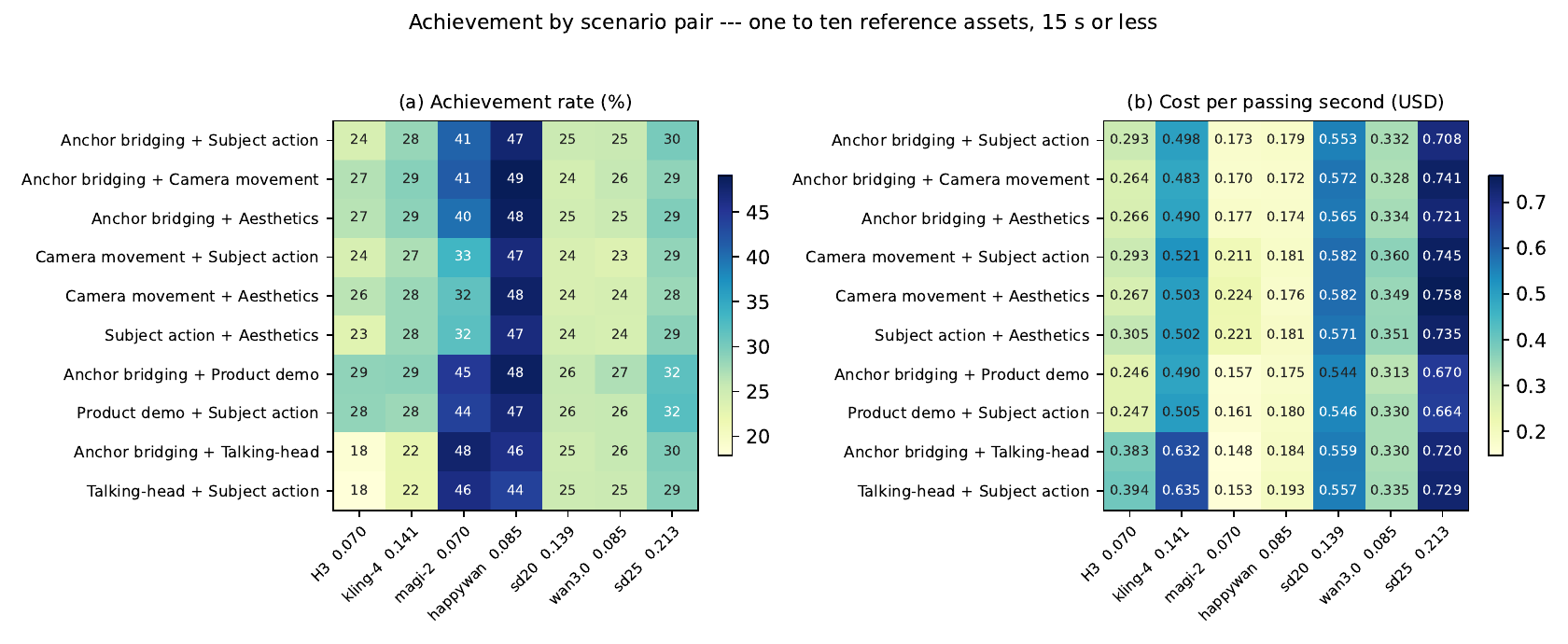}
  \caption{Task achievement in the tier every model can serve --- one to ten reference assets, 15\,s or less --- on the ten highest-volume scenario pairs. (a) Achievement rate. (b) The same view in money: each model's published list price per second of output divided by its achievement rate on that pair, which is the price paid per second of output that passes. Achievement requires a weighted total of at least 90 on the 1--5 scale and at least 4 on every emphasis dimension. Prices are the published list rate per second of output at roughly 720p, converted to USD at 7.1 CNY per USD, with H3 priced at 768P and magi-2 at 1080p, so panel (b) compares magnitude rather than like-for-like specification. Every vendor bills the duration of an input video as well as the output, so these rates --- published for generation without video input --- are a floor for the omni-reference cases the figure reports: the realised cost per passing second is higher for every model, by an amount that depends on how much reference video a case carries.}
  \label{fig:tier-main-pair}
\end{figure}

\begin{figure}[htbp]
  \centering
  \includegraphics[width=\textwidth]{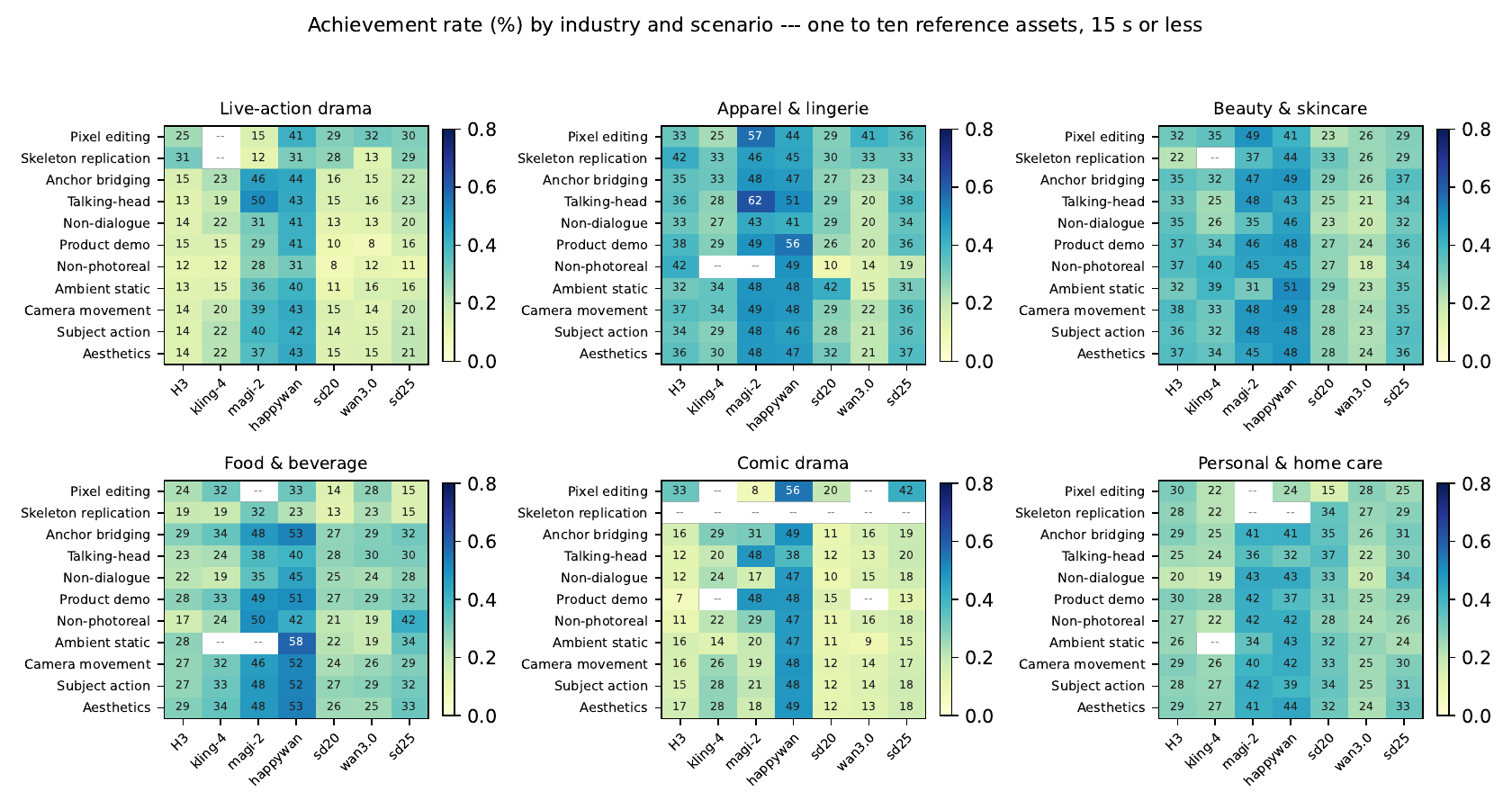}
  \caption{Task achievement in the same tier, by industry and scenario family, for the six largest industries. Read across a row for one scenario family in that industry, down a column for one model across that industry's scenarios. A blank cell is a model with too few units in that cell to report.}
  \label{fig:tier-main-industry}
\end{figure}

\paragraph{The tier every model can serve.}
One to ten reference assets and 15\,s or less is the only tier in which the whole model set can be compared on the same work. Figures~\ref{fig:tier-main-pair} and \ref{fig:tier-main-industry} give it two ways: by scenario pair, and by industry crossed with scenario family. One model ranks first on 44 of the 55 scenario pairs in which at least five models are comparable, and the other 11 go to a second model, which ranks first on every pair built on talking-head delivery. The margins are not uniform, and neither is the model behind. Across the ten highest-volume pairs the gap between first and second runs from 1.7 to 16.5 points, and the tightest margin anywhere in the tier is 0.7 points, on talking-head with non-dialogue narrative, where the two best-performing models are practically tied.

The industry view shows the same result is not one number per model. In the six largest industries the best-performing model of a scenario changes with the industry: in live-action drama one model ranks first on anchor bridging and another on product demo, and in personal and home care a third on subject action. A single rank per model would have to average these away.

\begin{figure}[htbp]
  \centering
  \includegraphics[width=\textwidth]{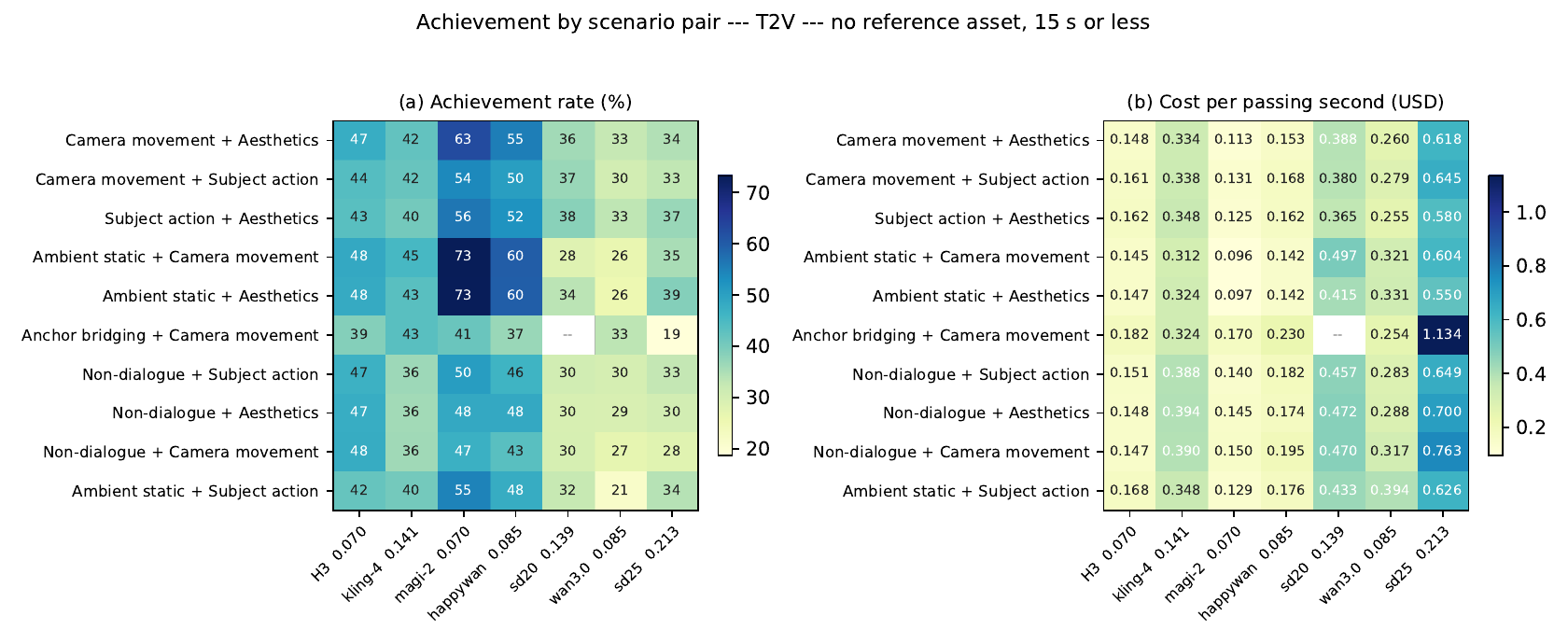}
  \caption{Task achievement on T2V --- no reference asset, 15\,s or less --- on the ten highest-volume scenario pairs, as rate and as cost per passing second. The model that ranks first in the main tier ranks first on a minority of pairs here, and the cheapest models are also the ones that rank first, so panel (b) separates the models more sharply than in Figure~\ref{fig:tier-main-pair}.}
  \label{fig:tier-t2v-pair}
\end{figure}

\paragraph{T2V.}
Take the reference assets away and the ranking changes. On T2V at 15\,s or less the model that ranked first in the main tier ranks first on 8 of 31 comparable pairs instead of 44 of 55, and a different model ranks first on 18 --- including seven of the ten highest-volume ones (Figure~\ref{fig:tier-t2v-pair}). Two pairs are decided by under a point, one of them by nothing at all: on non-dialogue narrative with aesthetics the two best-performing models achieve at the same rate. The cost panel separates the models more sharply here than anywhere else, because the cheapest models are also the ones that rank first.

\begin{figure}[htbp]
  \centering
  \includegraphics[width=\textwidth]{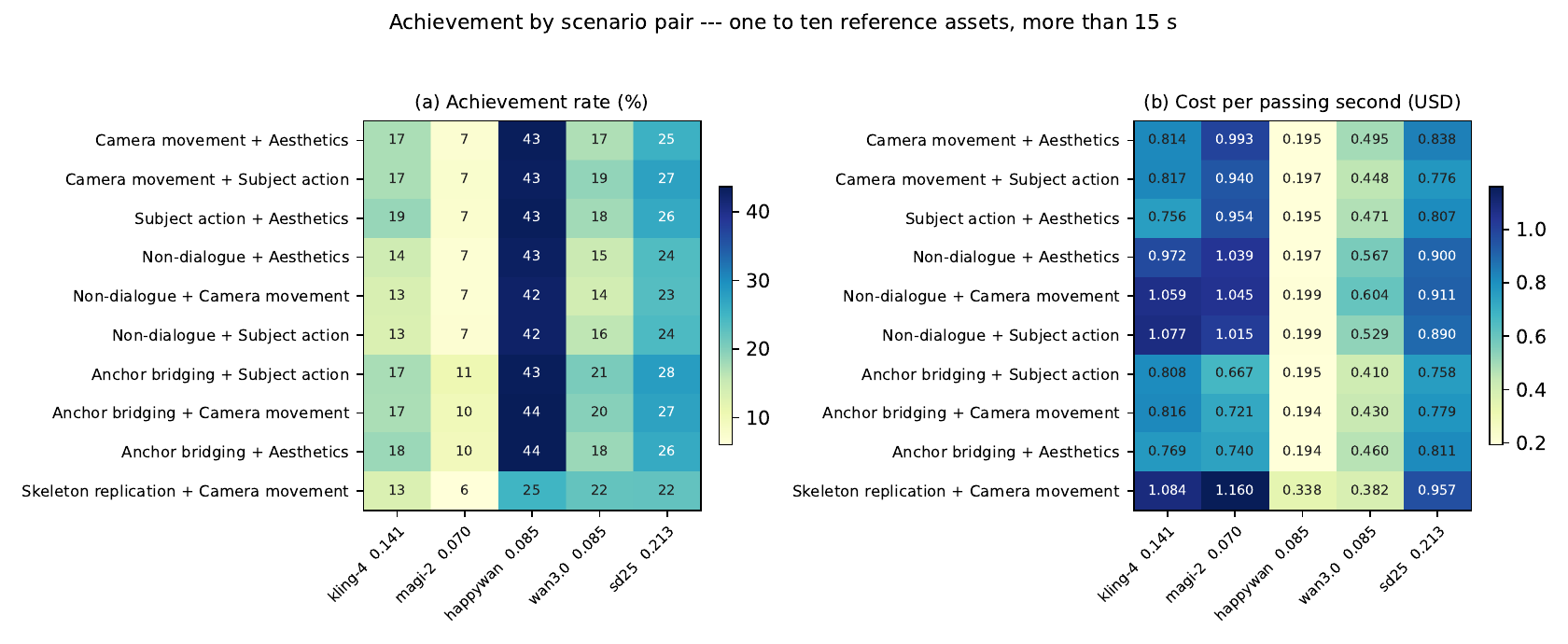}
  \caption{Task achievement on long output --- one to ten reference assets, more than 15\,s --- on the ten highest-volume scenario pairs, as rate and as cost per passing second. H3 and sd20 are absent: neither produces output above 15.1\,s, so neither can be given this work. Five models are compared.}
  \label{fig:tier-long-pair}
\end{figure}

\paragraph{Long output.}
Above 15\,s the model set narrows to the five models that can produce it, and H3 and sd20 are absent from the figure entirely --- not because they score badly but because they cannot be given the work. The best-performing model is the same as in the main tier and the model behind it is not: the margins are the widest of the three tiers, up to 19.2 points, and the two pairs on which it does not rank first are both built on skeleton replication, where a model absent from the top of every other tier ranks first instead (Figure~\ref{fig:tier-long-pair}).

\paragraph{Above ten reference assets.}
The tier above ten reference assets is not a comparison. Only two models were given enough of that work to report at all, and they are the two that can accept it; the other five appear in no cell of it. We report the tier and draw no figure from it, because a two-model table would read as a ranking of the model set when it is a statement about what the platform can route.

\subsection{Validity of the Judge Panel}
\label{sec:alignment}

A VLM judge is a measuring instrument, and an instrument is only as good as the evidence that it measures what it claims to. Four checks are specified to establish that evidence, each runnable on the snapshot already scored and none needing new human annotation: the judges must respond to controlled damage, they must agree where the rubric is clear, none may favour models from its own provider, and their scores must track human labels other groups have already published. What none of them reaches is whether an absolute score level is defensible; that is what the paired-comparison annotation of Section~\ref{sec:annotation} is for, and its results follow in a later version.

\paragraph{Perturbation sensitivity.} A judge that cannot tell a damaged video from an intact one is not measuring the capability the damage removed. The test, specified here, is direct: take scored cases, break exactly one capability, and require the judges to drop that dimension and hold the rest. The battery is eight perturbations that need no understanding of the video --- five on the output (mute the audio, swap in an unrelated track, reverse, stutter by dropping and duplicating frames, downscale and upscale), three on the input (a wrong reference asset, a negated constraint, a changed camera move). Each is paired within case, so case difficulty cancels; muting leaves the frames bit-identical, which makes the judges' noise floor measurable rather than assumed. 150--200 cases per perturbation would power a 0.3-point drop at 80\% even if that noise floor reaches 0.9, and the 248 tests are controlled at a 5\% false discovery rate.
 Video-Bench reports both halves of this in the video domain: rerunning its MLLM evaluation three times under identical deterministic configuration gives 67\% exact agreement with Krippendorff's $\alpha=0.867$, and re-running after a Gaussian blur moves the video-text consistency score by under 5\% relative \citep{videobench}.

\paragraph{Inter-judge agreement.} Where the rubric is unambiguous the three judges should agree, and where they diverge the question text is the problem. Per-dimension agreement among them therefore tells us which questions do their job and which need tightening; the protocol reports the disagreement rather than averaging it away.

\paragraph{Judge--vendor interaction.} A judge that scores its own maker's models higher is not measuring quality. Two of our three judges come from providers whose models are in the judged set; the third shares no provider with any judged model and serves as the reference. Comparing each judge's mean on same-provider models against its mean on the others, next to the same contrast for the reference judge, is the measurement we specify for self-enhancement bias \citep{mtbench}.

\paragraph{Agreement with external human labels.} Human labels for video editing already exist, and using them costs us nothing. EditEval publishes 1,280 edited videos from eight editing models, each rated on three dimensions by four annotators \citep{editeval}; TDVE-DB publishes 173,565 ratings over 3,857 edited videos \citep{tdve}. Scoring those videos with our editing questions would measure how well our scores track human judgement on cases our pipeline never saw.

\paragraph{Human validation: three estimands.} VBench~2.0 validates its evaluation by correlating, per dimension, human win ratios with machine win ratios, with a linear fit and Spearman's $\rho$ \citep{vbench2}. We specify a three-metric protocol instead, for a structural reason: win-ratio correlation is insensitive to \emph{global leniency}. A judge that inflates every model's scores by the same margin leaves every win ratio --- and therefore the correlation --- unchanged, while the achievement rates that production decisions depend on are systematically inflated. Our metrics target exactly the failure modes a production benchmark cannot tolerate:

\paragraph{Gap-class win rate.} Whether humans endorse the direction of the machine's score gap. With $g$ indexing the gap class and $d$ the dimension,
\begin{equation}
w_g^{(d)} \;=\; \frac{n^{(d)}_{g,\mathrm{win}} + \tfrac{1}{2}\,n^{(d)}_{g,\mathrm{tie}}}{n^{(d)}_{g}} ,
\label{eq:wg}
\end{equation}
where $n^{(d)}_{g,\mathrm{win}}$ is the number of pairs in which the human selected the side the machine scored higher, $n^{(d)}_{g,\mathrm{tie}}$ the number judged indistinguishable --- credited one half, since a tie endorses neither direction but is not a contradiction --- and $n^{(d)}_{g}$ the total pairs in that gap class. Closer to 1 is better.

\paragraph{Flaw rate.} Among videos the machine scored $k$, the fraction humans judge to carry a visible defect:
\begin{equation}
q_k^{(d)} \;=\; \frac{\sum_{i,m} h_{idm}\,\mathbb{1}[\,s_{idm}=k\,]}{\bigl|V_k^{(d)}\bigr|} ,
\label{eq:qk}
\end{equation}
where $h_{idm}\in\{0,1\}$ is the human flaw judgement for case $i$, dimension $d$, model $m$; $s_{idm}$ is the corresponding machine score; and $V_k^{(d)}$ is the set of videos whose machine score is exactly $k$. The estimand is defined per score level $k$, so $q_4$ and $q_5$ are separate quantities. Closer to 0 is better. Note what pairwise comparison cannot do here: it yields ordinal relations only and cannot recover an absolute offset, so direction is determined by $q_k$ alone.

\paragraph{Model-level achievement-rate bias.} The difference between the machine's and the human's achievement rate for generation model $m$:
\begin{equation}
b_m \;=\; \hat{p}^{\,\mathrm{mach}}_m - \hat{p}^{\,\mathrm{hum}}_m .
\label{eq:bm}
\end{equation}
Closer to 0 is better; the sign says whether the machine over- or under-reports achievement for that model.

\paragraph{Interval half-widths.} Equations~\eqref{eq:wg} and~\eqref{eq:qk} are single proportions, so the 95\% confidence interval half-width is
\begin{equation}
e \;=\; 1.96\sqrt{\frac{p(1-p)}{n}} .
\label{eq:ci-one}
\end{equation}
Equation~\eqref{eq:bm} is a difference of two proportions; with false-pass and false-fail rates $p_{FP}$ and $p_{FN}$,
\begin{equation}
e \;=\; 1.96\sqrt{\frac{p_{FP}(1-p_{FP}) + p_{FN}(1-p_{FN})}{n}} .
\label{eq:ci-two}
\end{equation}

\paragraph{How one paired comparison feeds both estimands.} The three questions of Section~\ref{sec:annotation} serve both: the first question yields one observation of Eq.~\eqref{eq:wg}, and the second and third yield two observations of Eq.~\eqref{eq:qk}. Machine scores, generation-model names and judge identities are not rendered in the annotation interface, so the human judgement cannot anchor on them.

Results for the four checks, and for $w_g$, $q_k$ and $b_m$ once the annotation completes, follow in a later version.

\section{Routing Design}
\label{sec:routing}

The capability map is built to be read by a router, not by a reader. A production request arrives as a prompt and a set of reference assets; a labelling pass gives it an industry and a set of requirement families; the models whose capability reaches that cell are its candidates; and the cell stores, for each candidate, the achievement rate measured on the snapshot and the model's list price. Routing is a lookup in that cell followed by the selection a cost-aware router makes:
\begin{equation}
a^{*} \;=\; \arg\min_{\substack{a \,\in\, \mathcal{A}(x) \\ \ell_a \,\geq\, \rho}} \frac{c_{a}}{r_{a}},
\label{eq:route}
\end{equation}
where $\mathcal{A}(x)$ is the set of candidates for input $x$, $c_a$ the list price per second of output, $r_a$ the achievement rate in that cell, $\ell_a$ the lower end of its confidence interval and $\rho$ a floor on achievement. The quantity minimised is the price of one second of output that passes --- dollars per passing second --- which is the quantity the cost panels of Section~\ref{sec:tiers} already report. The ratio needs no exchange rate between quality and money, because the two terms are already in commensurable units once divided; the floor is the one thing the router has to be told.

The floor is what keeps the ratio honest. Without it the rule buys a 5\% cheaper passing second from a model that passes one case in five, because a ratio rewards cheapness whether or not the output is usable. With it, a candidate has to be defensible as an achiever before its price is read at all.

The ratio form is what makes price matter here. A difference form, $r_a - \lambda c_a$, has to weigh a difference in achievement points against a difference in dollars per second, and the two only balance at a $\lambda$ far outside any plausible valuation: within a cell the achievement spread is 35 points while the price spread is \$0.14 per second. The ratio compares relative price against relative achievement instead, and the two are of the same order. Across the eleven cells in which at least five models are comparable, the selection differs from the highest-achievement model in three, and every one of those cells has candidates clearing the floor.

VidRouteBench writes the same choice as $\arg\max_a(\hat{u}_w - \lambda c_a)$ with $u_w = w^\top z$, and evaluates it at eight fixed budgets between \$0.01 and \$0.30 per clip rather than at one $\lambda$ \citep{vidroutebench}. Two things differ here. The direction $w$ is supplied rather than fitted --- it is the emphasis map of Section~\ref{sec:dims}, which states cell by cell which dimensions the cell targets --- so the utility needs no prediction, and the probe budget a learned router pays per new arm is spent once by the snapshot itself. And its sixteen arms span 121$\times$ in measured cost, against 3$\times$ across the seven models here, which is why its trade-off has room to operate and ours mostly does not.

The set of candidates is not a filter the router applies. It is what the tier structure of Section~\ref{sec:tiers} already says about capability: a model that cannot produce output of the length a request asks for is not a candidate for that request, and the fact that it is absent is a statement about the model rather than about the routing. A request for a 30\,s clip therefore has no H3 or sd20 to consider, and a request carrying more than ten reference assets has only the two models that accept them.

Figure~\ref{fig:routing} instantiates four cells that select three different models across four industries, all in the tier every model can serve, at a 25\% floor. The four show what the rule does when it has something to decide. In (A) the model with the highest achievement rate is also the cheapest per passing second, so the floor never comes into it. In (B) two models reach exactly the same achievement rate and the cheaper one is selected --- the case that a difference form cannot express, because the two are equal on its first term. In (C) five models clear the floor and the cheapest per passing second among them is selected over the one that leads by 4.6 points at 18\% more. In (D) the floor decides the cell: the cheapest model reaches 21.4\% on 1,240 units, which is not noise but is not usable either, and its lower bound of 19.2\% fails the floor, so the selection falls to the model with the highest achievement rate. (D) is also the thinnest cell --- three models clear the unit floor --- which is worth reading as a limit rather than a recommendation.

Two properties bound what routing can claim. The map is measured on the cases the platform happened to route, so a cell is dense where the platform already sends work and thin where it does not --- cell (B) of Figure~\ref{fig:routing} decides between two models at the same achievement rate on 31 and 62 units, and cell (D) has only three models above the unit floor. The achievement rates Eq.~\eqref{eq:route} reads are point estimates, and in a thin cell the ranking between two near-tied models is not resolved by the data --- which is why the floor is read on the lower end of a confidence interval rather than on the rate itself. Figure~\ref{fig:routing} uses the Wilson score interval. We checked the four cells under two alternatives, the Clopper--Pearson exact interval and an empirical-Bayes interval that shrinks the cell rate towards the model's global rate: all three select the same model in all four cells. The choice among intervals binds only at a higher floor, where the 31-unit model of (B) passes under Wilson and fails under the other two. The floor itself is not a statistical quantity --- it is the value a passing second is worth against a wasted one --- and it is a deployment input rather than a property of the benchmark. The four selections of Figure~\ref{fig:routing} are unchanged for any floor between 20\% and 35\%.

What the floor would be worth rests on the achievement rate meaning what it says, and that is the claim the validity work of Section~\ref{sec:alignment} is designed to test and has not yet tested: the four annotation-free checks are specified and not run, and $w_g$, $q_k$ and $b_m$ await the paired-comparison annotation. Until those results exist, a threshold on the achievement rate is a threshold on a machine judgement of task success, not on task success.

\clearpage
\begin{figure}[!ht]
  \centering
\begin{tikzpicture}[
    font=\scriptsize,
    req/.style={draw=gray!70, fill=gray!6, rounded corners=2pt, align=left,
                inner sep=3pt, text width=30mm},
    cell/.style={draw=blue!55!black, fill=blue!4, rounded corners=2pt,
                 align=left, inner sep=4pt, text width=76mm},
    sel/.style={draw=orange!75!black, fill=orange!10, rounded corners=2pt,
                align=center, inner sep=3pt, text width=26mm},
    arrow/.style={-{Stealth[length=2.4mm]}, semithick, draw=black!70},
    lab/.style={font=\scriptsize\bfseries, inner sep=0pt},
]

\node[req, anchor=north west] (a1) at (0,0)
  {Comic drama\\[1pt]
   {\tiny anchor bridging, talking-head, non-dialogue, non-photoreal,
    camera movement, subject action, aesthetics}\\[1pt]
   \emph{1--10 refs, $\le$15\,s}\\[2pt]
   {\tiny\itshape ``Take Pei Sheng (@image 1) as subject 1 and Qin Yan
    (@image 2) as subject 2 \ldots\ 3D semi-realistic character CG, cinematic
    \ldots''}};
\node[cell, right=8mm of a1.east, anchor=west] (a2) {%
  \begin{tabular}{@{}lrrrr@{}}
    model & achievement & lower bd & USD/s & USD/passing s\\ \hline
    \textbf{magi-2} & 56.5\% & 42.2\% & 0.070 & \textbf{0.125}\\
    happywan & 36.4\% & 30.0\% & 0.085 & 0.232\\
    H3$^\dagger$ & 18.2\% & 9.5\% & 0.070 & 0.387\\
    sd20$^\dagger$ & 10.0\% & 5.5\% & 0.139 & 1.394\\
    sd25$^\dagger$ & 13.5\% & 7.9\% & 0.213 & 1.578\\
  \end{tabular}};
\node[sel, right=8mm of a2.east, anchor=west] (a3)
  {\textbf{magi-2}\\ cheapest per passing\\ second among the\\ admitted, and\\ the highest rate};
\node[lab, left=2mm of a1.west] {A};
\draw[arrow] (a1) -- (a2);
\draw[arrow] (a2) -- (a3);

\node[req, below=6mm of a1.south west, anchor=north west] (b1)
  {Beauty \& skincare\\[1pt]
   {\tiny anchor bridging, talking-head, product demo, camera movement,
    subject action, aesthetics}\\[1pt] \emph{1--10 refs, $\le$15\,s}\\[2pt]
   {\tiny\itshape ``Ultra-realistic uplifting Malaysian romantic drama,
    cinematic 4K, vertical 9:16, 10 seconds. CHARACTER: Same Husna, identical
    facial features, beige hijab, cream blouse \ldots''}};
\node[cell, right=8mm of b1.east, anchor=west] (b2) {%
  \begin{tabular}{@{}lrrrr@{}}
    model & achievement & lower bd & USD/s & USD/passing s\\ \hline
    happywan & 58.1\% & 45.7\% & 0.085 & 0.146\\
    \textbf{magi-2} & 58.1\% & 40.8\% & 0.070 & \textbf{0.121}\\
    H3 & 39.5\% & 25.6\% & 0.070 & 0.178\\
    sd25 & 36.6\% & 31.0\% & 0.213 & 0.581\\
    sd20 & 33.6\% & 28.7\% & 0.139 & 0.414\\
    wan3.0$^\dagger$ & 31.6\% & 24.7\% & 0.085 & 0.268\\
  \end{tabular}};
\node[sel, right=8mm of b2.east, anchor=west] (b3)
  {\textbf{magi-2}\\ same achievement\\ as happywan, 18\%\\ cheaper: price decides};
\node[lab, left=2mm of b1.west] {B};
\draw[arrow] (b1) -- (b2);
\draw[arrow] (b2) -- (b3);

\node[req, below=6mm of b1.south west, anchor=north west] (c1)
  {Food \& beverage\\[1pt]
   {\tiny anchor bridging, product demo, camera movement, subject action,
    aesthetics}\\[1pt] \emph{1--10 refs, $\le$15\,s}\\[2pt]
   {\tiny\itshape ``Two shots in total. The film must be completely silent: no
    voice, narration, dialogue, background music, ambient sound or effects
    \ldots''}};
\node[cell, right=8mm of c1.east, anchor=west] (c2) {%
  \begin{tabular}{@{}lrrrr@{}}
    model & achievement & lower bd & USD/s & USD/passing s\\ \hline
    happywan & 61.0\% & 49.9\% & 0.085 & 0.138\\
    kling-4 & 57.1\% & 43.3\% & 0.141 & 0.246\\
    \textbf{H3} & 56.5\% & 44.1\% & 0.070 & \textbf{0.125}\\
    magi-2 & 55.3\% & 41.2\% & 0.070 & 0.127\\
    sd25 & 40.2\% & 34.0\% & 0.213 & 0.529\\
    wan3.0$^\dagger$ & 33.3\% & 19.2\% & 0.085 & 0.254\\
    sd20$^\dagger$ & 29.0\% & 19.2\% & 0.139 & 0.480\\
  \end{tabular}};
\node[sel, right=8mm of c2.east, anchor=west] (c3)
  {\textbf{H3}\\ happywan leads by\\ 4.6 points and costs\\ 18\% more: not repaid};
\node[lab, left=2mm of c1.west] {C};
\draw[arrow] (c1) -- (c2);
\draw[arrow] (c2) -- (c3);

\node[req, below=6mm of c1.south west, anchor=north west] (d1)
  {Apparel \& intimates\\[1pt]
   {\tiny anchor bridging, talking-head, product demo, camera movement,
    subject action, aesthetics}\\[1pt] \emph{1--10 refs, $\le$15\,s}\\[2pt]
   {\tiny\itshape ``A 10-second vertical 9:16 live-action apparel talking-head
    video \ldots\ Character A: the presenter speaks on camera, lip-synced to
    her own lines \ldots''}};
\node[cell, right=8mm of d1.east, anchor=west] (d2) {%
  \begin{tabular}{@{}lrrrr@{}}
    model & achievement & lower bd & USD/s & USD/passing s\\ \hline
    \textbf{sd25} & 51.1\% & 37.2\% & 0.213 & \textbf{0.417}\\
    sd20 & 32.5\% & 27.4\% & 0.139 & 0.429\\
    wan3.0$^\dagger$ & 21.4\% & 19.2\% & 0.085 & 0.395\\
  \end{tabular}};
\node[sel, right=8mm of d2.east, anchor=west] (d3)
  {\textbf{sd25}\\ the cheapest model\\ fails the floor at\\ 21.4\%; the floor\\ decides this cell};
\node[lab, left=2mm of d1.west] {D};
\draw[arrow] (d1) -- (d2);
\draw[arrow] (d2) -- (d3);

\end{tikzpicture}
  \caption{Routing a production request through the capability map, instantiated on four cells in the tier every model can serve, at a 25\% floor. Labelling names a cell; the models whose capability reaches that cell are the candidates; the lookup returns, per candidate, the achievement rate measured on that cell, the lower end of its Wilson interval, and the list price. A candidate is admitted only if its lower bound clears the floor --- a dagger marks one that does not --- and among the admitted the selection minimises the price of one second of output that passes, the last column. In (A) the admitted model with the highest rate is also the cheapest per passing second, so the floor never comes into it. In (B) two models reach exactly the same rate and the cheaper is selected. In (C) five models clear the floor and the cheapest per passing second is selected over the one leading by 4.6 points at 18\% more. In (D) the floor decides the cell: the cheapest model reaches 21.4\% on 1,240 units, so its 19.2\% lower bound is not noise, and it is not usable either. Prices are the published list rate per second of output at roughly 720p for generation without video input, converted to USD at 7.1 CNY per USD; input video duration is billed by every vendor, so these are floors.}
  \label{fig:routing}
\end{figure}

\section{Insights and Discussions}
\label{sec:insights}

\subsection{Elo Rankings Do Not Transfer to Production}
\label{sec:insights-elo}

The two counterexamples of Section~\ref{sec:related-arena} --- wan3.0's editing capability versus its Elo standing, and H3's quality on short clips versus its arena position --- are not anecdotes; they are the expected behavior of a single scalar ranking applied to a many-industry, many-scenario capability space. The largest public arena states the same premise in its own methodology: ``Text to video models vary in capability across use cases \ldots{} The model a studio chooses for a brand film is not necessarily the one a product team chooses for UI motion demos'' \citep{aa}. Different industries have different content requirements, and different application scenarios stress different capability dimensions, so they naturally have different best models.

Our own snapshot quantifies exactly what a ranking erases. Within one industry the best-performing model changes from scenario to scenario --- in live-action drama magi-2 ranks first on anchor bridging and talking-head delivery while happywan ranks first on camera movement and subject action --- and the best-performing model on a scenario changes again from industry to industry. Above ten reference assets the comparison narrows to the two models that can accept the work. A single scalar cannot carry this structure: it would name one model and be wrong in most of the cells a production team actually works in. A community that deploys ``the Elo winner'' wholesale is therefore systematically mis-served, which is why ViCoBench's deliverable is per-industry, per-scenario, per-tier achievement --- \emph{which model to use where} --- rather than \emph{which model is first}.

\subsection{Challenges, Current Solutions, and Future Work}
\label{sec:challenges}

Following the practice of framing open problems as an agenda rather than a list of shortcomings, we discuss five challenges that the field of production-scale video generation evaluation faces, together with ViCoBench's current solutions and the next steps.

\paragraph{Challenge 1: VLM judges are globally lenient.}
VLM judges tend to award high scores across the board, which inflates achievement rates even when model \emph{orderings} look correct --- exactly the failure mode that win-ratio correlation cannot detect. \emph{Current solution:} the high-score-inflation metric $q_k$ makes leniency directly measurable, and three VLM judges plus human validation keep any single judge's bias from deciding verdicts. \emph{Future work:} per-dimension calibration layers that map raw judge scores onto human-aligned scales, so that reported achievement rates are calibrated quantities. That loop --- human data adjusting the scorer --- is what the annotations of this paper do not close: they certify the judges rather than tune them.

\paragraph{Challenge 2: production distributions drift.}
A benchmark sampled from production must track production: the mix of industries, scenarios, and task types changes as the business evolves, and a static snapshot ages quickly. \emph{Current solution:} reservoir sampling with uniform probability over the continuously growing task stream keeps the production-sampled dataset current by construction. \emph{Future work:} explicit drift monitoring of the sampled distribution, and versioned questionnaire and dataset snapshots, so that results over time remain comparable across releases.

\paragraph{Challenge 3: weights and aggregation are externally specified.}
The scenario-to-dimension weighted mapping and the aggregation across the three judges are currently fixed by external specification rather than estimated from data. \emph{Current solution:} the fine-grained scenario labels supply the weighting map, and the task-achievement criterion (weighted total $\geq$ 90, every emphasis dimension $\geq$ 4) is explicit and auditable. \emph{Future work:} inferring the weights and the aggregation rule directly from validation data, closing the loop between human judgment and the scoring pipeline.

\paragraph{Challenge 4: a judge's validity has to be measured, not assumed.}
A set of VLM judges can be reproducible, internally consistent, and still measure the wrong thing. The field's standard answer is a correlation against human win ratios, which we argue misses global leniency (Section~\ref{sec:alignment}). \emph{Current solution:} four checks that need no new annotation and run on the snapshot already scored --- the judges' response to controlled damage, agreement among the three of them, whether a judge favours models from its own provider, and agreement with the human labels EditEval and TDVE-DB have already published --- together with a fully specified paired-comparison protocol on the 275-case cross-model set that measures score-gap direction ($w_g$), high-score inflation ($q_k$) and achievement-rate bias ($b_m$) instead of a single correlation. \emph{Future work:} the results, each of which decides something. A dimension on which the three judges diverge is a dimension whose question text gets rewritten; a dimension that does not move when the damage that removes its capability is applied is dropped or re-anchored; a judge whose same-provider margin exceeds the reference judge's is reported as self-enhancement; and $q_k$ decides whether reported achievement rates need per-dimension calibration layers before they can be compared across releases.

\paragraph{Challenge 5: the models do not receive tasks of equal difficulty.}
Generation mode is held constant and the reference-asset count is now conditioned on (Section~\ref{sec:data}), but two sources of unequal difficulty remain. The first is duration: the generated length runs from a median of 5.0\,s for kling-4 to 19.3\,s for magi-2, and the ceiling runs from 15.1\,s for H3 and sd20 to 45.0\,s for happywan, so the model capped at 15\,s is never asked for the 30\,s task another model is asked for routinely. The second is that the tier itself is a property of each model's own case pool rather than a controlled factor --- the models draw from different production streams, which is why kling-4 is 84.9\% text-to-video and happywan almost never is. \emph{Current solution:} the reference-asset view of Section~\ref{sec:data} makes the mix visible and reports achievement rates within buckets, and the kind of asset matters as much as the count --- magi-2 passes 7.8\% of cases carrying a reference video against 51.8\% of those carrying none. \emph{Future work:} the same conditioning on duration and on asset kind, and a sampling design that draws each model's cases from a common task-demand tier, so that a model is compared with the others on the tasks all of them can attempt.

\section{Conclusion}
\label{sec:conclusion}

ViCoBench is a benchmark for commercial video generation capability built on large-scale real production tasks: more than ten million tasks mined into 36+ industries and 180+ application scenarios; per-model case pools drawn by uniform reservoir sampling and scored fully automatically against 31 static, evidence-carrying questions by three different VLM judges; and a 275-case cross-model validation set with a three-metric human-alignment protocol ($w_g$, $q_k$, $b_m$) that measures what win-ratio correlation cannot --- global leniency and task-achievement deviation. The current snapshot of seven models already demonstrates the central claim: the best-performing model changes with the application scenario, with the industry, and with the task-demand tier, so the useful deliverable is achievement conditioned on all three --- and a single ranking is precisely the product a production environment cannot use. Reproducibility rests on the static questionnaire, the fully automated machine scoring, the dual (production-sampled and cross-model) datasets, and the published validation method; the case pools continue to grow with production.

\section{Data Availability}
\label{sec:availability}

The data is released in two parts.

A demo set is released with the labeling and scoring code: the cases with their prompts, reference assets, generated results, scenario labels, machine scores and annotation records. It is enough to run the pipeline end to end --- labeling, scoring, aggregation, and the alignment metrics --- but it does not reproduce the results reported in this paper. The released cases are a demo subset, and privacy restrictions keep the rest of the production cases from being distributed.

The full dataset is available on request. Researchers who need it to reproduce the reported numbers should contact the authors by email; requests are reviewed individually and access is granted under a data-use agreement.

Everything required to reproduce the reported numbers is specified in the paper itself: the 31 evaluation questions and their scoring protocol (Section~\ref{sec:dims}), the weighted aggregation rule, the labeling procedure that assigns each case its industry, application scenario, and applicable dimensions (Section~\ref{sec:data}), and the three alignment metrics ($w_g$, $q_k$, $b_m$) together with the annotation design that produces them (Sections~\ref{sec:annotation} and \ref{sec:alignment}).

\section{Declaration of Generative AI Use}
\label{sec:genai}

A text-to-text generative AI assistant was used in preparing this manuscript. It drafted and revised prose, and it wrote the analysis scripts that aggregate the snapshot into the figures and tables reported here. It is not an author of this paper.

The assistant did not score any case. Every score in this paper was produced by the three video-language-model judges of Section~\ref{sec:suite}, run in the production pipeline on the snapshot described in Appendix~\ref{app:models}, and every number reported here is read off that snapshot by the aggregation code released with the dataset. The 31 evaluation questions, the weighted aggregation rule and the labeling procedure were written and reviewed by the authors.

The authors take full responsibility for the entire contents of this paper, including any text produced with the assistance of the tool.

\bibliographystyle{unsrtnat}
\bibliography{refs}

\begin{thebibliography}{54}
\providecommand{\natexlab}[1]{#1}
\providecommand{\url}[1]{\texttt{#1}}
\expandafter\ifx\csname urlstyle\endcsname\relax
  \providecommand{\doi}[1]{doi: #1}\else
  \providecommand{\doi}{doi: \begingroup \urlstyle{rm}\Url}\fi

\bibitem[Zheng et~al.(2025)Zheng, Huang, Liu, Zou, He, Zhang, Gu, Zhang, He,
  Zheng, Qiao, and Liu]{vbench2}
Dian Zheng, Ziqi Huang, Hongbo Liu, Kai Zou, Yinan He, Fan Zhang, Lulu Gu,
  Yuanhan Zhang, Jingwen He, Wei-Shi Zheng, Yu~Qiao, and Ziwei Liu.
\newblock Vbench-2.0: Advancing video generation benchmark suite for intrinsic
  faithfulness.
\newblock \emph{arXiv preprint arXiv:2503.21755}, 2025.

\bibitem[{OpenRouter}(2026)]{openrouter}
{OpenRouter}.
\newblock Video leaderboard.
\newblock \url{https://openrouter.ai/videos}, 2026.
\newblock Accessed 2026-12-17. 12 tasks in 8 groups; scores licensed CC BY 4.0;
  per-question grades and model outputs are not published.

\bibitem[{Artificial Analysis}(2026)]{aa}
{Artificial Analysis}.
\newblock Video arena methodology: Aa-video-t2v v2.1, aa-video-i2v v2.1,
  aa-video-editing v1.2.
\newblock \url{https://artificialanalysis.ai/methodology/video}, 2026.
\newblock Accessed 2026-12-17. Bradley--Terry Elo over pairwise human votes;
  AA-Video-T2V v2.1 uses 1,000 prompts.

\bibitem[Wang et~al.(2025{\natexlab{a}})Wang, Yu, Cheng, Chen, Wang, Zang,
  Pang, Zhan, Zhu, Wu, Liang, and Fan]{tdve}
Juntong Wang, Xuan Yu, Jiaxin Cheng, Yihao Chen, Jiapeng Wang, Qi~Zang, Jinhua
  Pang, Kun Zhan, Xinwei Zhu, Kangheng Wu, Chao Liang, and Chenyou Fan.
\newblock Tdve-assessor: Benchmark and assessing the quality of text-driven
  video editing.
\newblock \emph{arXiv preprint arXiv:2505.19535}, 2025{\natexlab{a}}.

\bibitem[Zhang et~al.(2025)Zhang, Li, Wu, Zhang, Gao, and Li]{editeval}
Guozhen Zhang, Xinzhuo Li, Xian Wu, Dong Zhang, Yuan Gao, and Xuelong Li.
\newblock {EditEval}: Benchmarking text-guided video editing.
\newblock In \emph{Proceedings of the 33rd ACM International Conference on
  Multimedia (MM '25)}, 2025.
\newblock \doi{10.1145/3746027.3760604}.

\bibitem[Huang et~al.(2023)Huang, He, Yu, Zhang, Si, Jiang, Zhang, Wu, Jin,
  Chanpaisit, Wang, Chen, Wang, Lin, Qiao, and Liu]{vbench}
Ziqi Huang, Yinan He, Jiashuo Yu, Fan Zhang, Chenyang Si, Yuming Jiang, Yuanhan
  Zhang, Tianxing Wu, Qingyang Jin, Nattapol Chanpaisit, Yaohui Wang, Xinyuan
  Chen, Limin Wang, Dahua Lin, Yu~Qiao, and Ziwei Liu.
\newblock Vbench: Comprehensive benchmark suite for video generative models.
\newblock \emph{arXiv preprint arXiv:2311.17982}, 2023.

\bibitem[Liu et~al.(2023{\natexlab{a}})Liu, Cun, Liu, Wang, Zhang, Chen, Liu,
  Zeng, Chan, and Shan]{evalcrafter}
Yaofang Liu, Xiaodong Cun, Xuebo Liu, Xintao Wang, Yong Zhang, Haoxin Chen,
  Yang Liu, Tieyong Zeng, Raymond Chan, and Ying Shan.
\newblock Evalcrafter: Benchmarking and evaluating large video generation
  models.
\newblock \emph{arXiv preprint arXiv:2310.11440}, 2023{\natexlab{a}}.

\bibitem[Liu et~al.(2023{\natexlab{b}})Liu, Li, Ren, Gao, Li, Chen, Sun, and
  Hou]{fetv}
Yuanxin Liu, Lei Li, Shuhuai Ren, Rundong Gao, Shicheng Li, Sishuo Chen,
  Xu~Sun, and Lu~Hou.
\newblock Fetv: A benchmark for fine-grained evaluation of open-domain
  text-to-video generation.
\newblock \emph{arXiv preprint arXiv:2311.01813}, 2023{\natexlab{b}}.

\bibitem[Sun et~al.(2024)Sun, Huang, Liu, Wu, Xu, Li, and Liu]{t2vcompbench}
Kaiyue Sun, Kaiyi Huang, Xian Liu, Yue Wu, Zihan Xu, Zhenguo Li, and Xihui Liu.
\newblock T2v-compbench: A comprehensive benchmark for compositional
  text-to-video generation.
\newblock \emph{arXiv preprint arXiv:2407.14505}, 2024.

\bibitem[Yuan et~al.(2024)Yuan, Huang, Xu, Liu, Zhang, Shi, Zhu, Cheng, Luo,
  and Yuan]{chronomagic}
Shenghai Yuan, Jinfa Huang, Yongqi Xu, Yaoyang Liu, Shaofeng Zhang, Yujun Shi,
  Ruijie Zhu, Xinhua Cheng, Jiebo Luo, and Li~Yuan.
\newblock Chronomagic-bench: A benchmark for metamorphic evaluation of
  text-to-time-lapse video generation.
\newblock \emph{arXiv preprint arXiv:2406.18522}, 2024.

\bibitem[Bansal et~al.(2025)Bansal, Peng, Bitton, Goldenberg, Grover, and
  Chang]{videophy2}
Hritik Bansal, Clark Peng, Yonatan Bitton, Roman Goldenberg, Aditya Grover, and
  Kai-Wei Chang.
\newblock Videophy-2: A challenging action-centric physical commonsense
  evaluation in video generation.
\newblock \emph{arXiv preprint arXiv:2503.06800}, 2025.

\bibitem[Tragoudaras et~al.(2025)Tragoudaras, Zhang, Cherniavskii, Vozikis,
  Nijdam, Prinzhorn, Bodracska, Sebe, Zadaianchuk, and Gavves]{morpheus}
Antonios Tragoudaras, Chenyu Zhang, Daniil Cherniavskii, Antonios Vozikis,
  Thijmen Nijdam, Derck W.~E. Prinzhorn, Mark Bodracska, Nicu Sebe, Andrii
  Zadaianchuk, and Efstratios Gavves.
\newblock Evaluating newtonian mechanics in video generative models with real
  physical systems.
\newblock \emph{arXiv preprint arXiv:2504.02918}, 2025.

\bibitem[Gu et~al.(2025)Gu, Liu, Zeng, Nagarajan, Zhu, Hong, Fan, Yan, Zhou,
  Liu, and Wang]{phyworldbench}
Jing Gu, Xian Liu, Yu~Zeng, Ashwin Nagarajan, Fangrui Zhu, Daniel Hong, Yue
  Fan, Qianqi Yan, Kaiwen Zhou, Ming-Yu Liu, and Xin~Eric Wang.
\newblock "phyworldbench": A comprehensive evaluation of physical realism in
  text-to-video models.
\newblock \emph{arXiv preprint arXiv:2507.13428}, 2025.
\newblock ICLR 2026 oral.

\bibitem[Sanli et~al.(2025)Sanli, Tezcan, Erdem, and Erdem]{physvidbench}
Enes Sanli, Baris~Sarper Tezcan, Erkut Erdem, and Aykut Erdem.
\newblock Physvidbench: Language-grounded evaluation of physical commonsense in
  text-to-video models.
\newblock \emph{arXiv preprint arXiv:2507.15824}, 2025.

\bibitem[Chen et~al.(2026{\natexlab{a}})Chen, Li, Gan, Wang, Wang, Zhang, Liu,
  and Zhang]{pvbench}
Kaiwei Chen, Moran Li, Zhenye Gan, Yabiao Wang, Chengjie Wang, Kexin Zhang,
  Yong Liu, and Jiangning Zhang.
\newblock Pvbench: Quantifying physical plausibility in video generation with
  object-level physical measurements.
\newblock \emph{arXiv preprint arXiv:2610.26711}, 2026{\natexlab{a}}.

\bibitem[Gao et~al.(2026{\natexlab{a}})Gao, Liu, Peng, Lin, Qin, Jiang, Li,
  Xiao, Zheng, Yang, and Na]{wmlephysics}
Mingju Gao, Qingle Liu, Yuzhao Peng, Xinjie Lin, Ziming Qin, Zheng Jiang, Wenyi
  Li, Calvin Xiao, Youjie Zheng, Kaisen Yang, and Qinhuai Na.
\newblock World models' last exam in physics.
\newblock \emph{arXiv preprint arXiv:2610.08791}, 2026{\natexlab{a}}.

\bibitem[Bai et~al.(2025{\natexlab{a}})Bai, Liang, Galoaa, Nandi, Moezzi, He,
  and Ostadabbas]{moreset}
Xiangyu Bai, He~Liang, Bishoy Galoaa, Utsav Nandi, Shayda Moezzi, Yuhang He,
  and Sarah Ostadabbas.
\newblock Moregen: Multi-agent motion-reasoning engine for code-based
  text-to-video synthesis.
\newblock \emph{arXiv preprint arXiv:2512.04221}, 2025{\natexlab{a}}.

\bibitem[Wei et~al.(2026{\natexlab{a}})Wei, Han, Chen, Li, Jiang, Liu, Li,
  Qing, Wang, Xing, Chu, Hong, He, Zhou, Yu, Shi, Zou, Zhu, Zhang, Zhang, Liu,
  Liu, and Shan]{msavbench}
Yujie Wei, Yujin Han, Zhekai Chen, Yongming Li, Kaixun Jiang, Zhihang Liu,
  Quanhao Li, Zhiwu Qing, Xiang Wang, Zhen Xing, Ruihang Chu, Lingyi Hong,
  Yefei He, Junjie Zhou, Junqiu Yu, Yang Shi, Difan Zou, Kai Zhu, Shiwei Zhang,
  Yingya Zhang, Yu~Liu, Xihui Liu, and Hongming Shan.
\newblock Msavbench: Towards comprehensive and reliable evaluation of
  multi-shot audio-video generation.
\newblock \emph{arXiv preprint arXiv:2605.20183}, 2026{\natexlab{a}}.

\bibitem[Wei et~al.(2026{\natexlab{b}})Wei, Zhang, Tan, Zhu, Zhang, Chen,
  Zhang, Xu, Jin, and Liu]{videoweaver}
Jianhui Wei, Yan Zhang, Jie Tan, Hengchuan Zhu, Xiaotian Zhang, Ziyi Chen,
  Daoan Zhang, Wei Xu, Yeying Jin, and Zuozhu Liu.
\newblock Videoweaver: Evaluating and evolving skills for agentic long video
  generation.
\newblock \emph{arXiv preprint arXiv:2606.08091}, 2026{\natexlab{b}}.

\bibitem[Zhang et~al.(2026{\natexlab{a}})Zhang, Song, Zhou, Liu, He, Han, and
  Wang]{vahbench}
Hongbo Zhang, Liuyang Song, Hang Zhou, Xinchen Liu, Wei He, Kai Han, and Yunhe
  Wang.
\newblock Vahbench: A harness benchmark for agentic long-video generation.
\newblock \emph{arXiv preprint arXiv:2611.20535}, 2026{\natexlab{a}}.

\bibitem[Bugliarello et~al.(2025)Bugliarello, Arnab, Paiss, Koh, Kindermans,
  and Schmid]{wyd}
Emanuele Bugliarello, Anurag Arnab, Roni Paiss, Christy Koh, Pieter-Jan
  Kindermans, and Cordelia Schmid.
\newblock What are you doing? a closer look at controllable human video
  generation.
\newblock \emph{arXiv preprint arXiv:2503.04666}, 2025.

\bibitem[Ling et~al.(2025)Ling, Zhu, Wu, Li, Feng, Yang, Hao, Zhu, Wu, and
  Chu]{vmbench}
Xinran Ling, Chen Zhu, Meiqi Wu, Hangyu Li, Xiaokun Feng, Cundian Yang, Aiming
  Hao, Jiashu Zhu, Jiahong Wu, and Xiangxiang Chu.
\newblock Vmbench: A benchmark for perception-aligned video motion generation.
\newblock \emph{arXiv preprint arXiv:2503.10076}, 2025.

\bibitem[Xiang et~al.(2026)Xiang, Fang, Tan, Schuetz, Delp, Fei-Fei, and
  Adeli]{humanscore}
Tiange Xiang, Yusu Fang, Tian Tan, Narayan Schuetz, Scott Delp, Li~Fei-Fei, and
  Ehsan Adeli.
\newblock Humanscore: Benchmarking human motions in generated videos.
\newblock \emph{arXiv preprint arXiv:2604.20157}, 2026.

\bibitem[Wu et~al.(2026)Wu, Fang, Sun, Xing, Wu, Wang, Huang, Zhou, He, Chen,
  and Chen]{animationbench}
Leyi Wu, Pengjun Fang, Kai Sun, Yazhou Xing, Yinwei Wu, Songsong Wang, Ziqi
  Huang, Dan Zhou, Yingqing He, Ying-Cong Chen, and Qifeng Chen.
\newblock Animationbench: Are video models good at character-centric animation?
\newblock \emph{arXiv preprint arXiv:2604.15299}, 2026.

\bibitem[Jiang et~al.(2026{\natexlab{a}})Jiang, Zheng, Qiao, Huang, Wang, Bo,
  Peng, Chen, Zhou, and Jin]{vgabench}
Longteng Jiang, DanDan Zheng, Qianqian Qiao, Heng Huang, Huaye Wang, Yihang Bo,
  Bao Peng, Jingdong Chen, Jun Zhou, and Xin Jin.
\newblock Vga-bench: A unified benchmark and multi-model framework for video
  aesthetics and generation quality evaluation.
\newblock \emph{arXiv preprint arXiv:2604.10127}, 2026{\natexlab{a}}.

\bibitem[Jiang et~al.(2026{\natexlab{b}})Jiang, Zheng, Qiao, Huang, Wang, Bo,
  Peng, Chen, Zhou, and Jin]{vgabenchv2}
Longteng Jiang, DanDan Zheng, Qianqian Qiao, Heng Huang, Huaye Wang, Yihang Bo,
  Bao Peng, Jingdong Chen, Jun Zhou, and Xin Jin.
\newblock Vga-benchv2: An expanded unified benchmark and multi-model framework
  for evaluating video aesthetics and generation quality.
\newblock \emph{arXiv preprint arXiv:2608.25452}, 2026{\natexlab{b}}.

\bibitem[Zhang et~al.(2026{\natexlab{b}})Zhang, Song, Fu, Yang, and
  Zhao]{scivbench}
Diandian Zhang, Tingyu Song, Lin Fu, Zheyuan Yang, and Yilun Zhao.
\newblock Sci-vbench: Evaluating knowledge- and reasoning-intensive video
  generation in science domains.
\newblock \emph{arXiv preprint arXiv:2608.09873}, 2026{\natexlab{b}}.

\bibitem[He et~al.(2026)He, Wei, Cheng, Ma, Zhang, Li, Wen, Jiang, Liu, Hao,
  Cai, Wu, Du, Zou, Yang, Sun, Yang, Nie, Allen, Wang, Galley, Gao, and
  Zhai]{vgibench}
Xuan He, Cong Wei, Yuhao Cheng, Linrui Ma, Yuxuan Zhang, Zuojun Li, Yuhao Wen,
  Jize Jiang, Zeyi Liu, Yuren Hao, Songcheng Cai, Keming Wu, Penghui Du, Kai
  Zou, Rui Yang, Chenkai Sun, Ke~Yang, Ping Nie, Kelsey~R Allen, Chenglong
  Wang, Michel Galley, Jianfeng Gao, and ChengXiang Zhai.
\newblock Vgi-bench: Probing visual intelligence in video generation models.
\newblock \emph{arXiv preprint arXiv:2608.19583}, 2026.

\bibitem[Wang et~al.(2026)Wang, Wang, Lin, Ji, Wiedemer, Gao, Luo, Qian, Huang,
  Hong, Ge, Ma, He, Zhou, Guo, Mei, Li, Xing, Zhao, Yu, Xiao, Jiao, Hou, Zhang,
  Xu, Zhong, Zhao, Fang, Kitaoka, Xu, Xu, Blacutt, Nguyen, Song, Sun, Wen, He,
  Wang, Wang, Yang, Ma, Millière, Shi, Vasconcelos, Khashabi, Yuille, Du, Liu,
  Li, Lin, Liu, Kumar, Li, Yang, Cai, and Deng]{vbvr}
Maijunxian Wang, Ruisi Wang, Juyi Lin, Ran Ji, Thaddäus Wiedemer, Qingying
  Gao, Dezhi Luo, Yaoyao Qian, Lianyu Huang, Zelong Hong, Jiahui Ge, Qianli Ma,
  Hang He, Yifan Zhou, Lingzi Guo, Lantao Mei, Jiachen Li, Hanwen Xing, Tianqi
  Zhao, Fengyuan Yu, Weihang Xiao, Yizheng Jiao, Jianheng Hou, Danyang Zhang,
  Pengcheng Xu, Boyang Zhong, Zehong Zhao, Gaoyun Fang, John Kitaoka, Yile Xu,
  Hua Xu, Kenton Blacutt, Tin Nguyen, Siyuan Song, Haoran Sun, Shaoyue Wen,
  Linyang He, Runming Wang, Yanzhi Wang, Mengyue Yang, Ziqiao Ma, Raphaël
  Millière, Freda Shi, Nuno Vasconcelos, Daniel Khashabi, Alan Yuille, Yilun
  Du, Ziming Liu, Bo~Li, Dahua Lin, Ziwei Liu, Vikash Kumar, Yijiang Li, Lei
  Yang, Zhongang Cai, and Hokin Deng.
\newblock A very big video reasoning suite.
\newblock \emph{arXiv preprint arXiv:2602.20159}, 2026.

\bibitem[Yuan et~al.(2025)Yuan, He, Deng, Ye, Huang, Lin, Luo, and
  Yuan]{opens2v}
Shenghai Yuan, Xianyi He, Yufan Deng, Yang Ye, Jinfa Huang, Bin Lin, Jiebo Luo,
  and Li~Yuan.
\newblock Opens2v-nexus: A detailed benchmark and million-scale dataset for
  subject-to-video generation.
\newblock \emph{arXiv preprint arXiv:2505.20292}, 2025.

\bibitem[Tang et~al.(2026)Tang, Lu, Yang, Zhao, Zhang, Peng, Li, Fan, Zhong,
  Zhang, Li, Zhang, Gao, Zhao, and Dong]{proxygenbench}
Zhenchen Tang, Haolin Lu, Songlin Yang, Xiaotong Zhao, Ran Zhang, Bo~Peng,
  Shuai Li, Haotian Fan, Haobin Zhong, Yanni Zhang, Songlian Li, Ning Zhang,
  Xun Gao, Alan Zhao, and Jing Dong.
\newblock Proxygenbench: Benchmarking proxy-guided video generation.
\newblock \emph{arXiv preprint arXiv:2611.34457}, 2026.

\bibitem[Wang et~al.(2025{\natexlab{b}})Wang, Duan, Jia, Zhao, Yang, Zhang,
  Chen, Wang, Xing, Zhai, and Min]{love}
Jiarui Wang, Huiyu Duan, Ziheng Jia, Yu~Zhao, Woo~Yi Yang, Zicheng Zhang,
  Zijian Chen, Juntong Wang, Yuke Xing, Guangtao Zhai, and Xiongkuo Min.
\newblock Love: Benchmarking and evaluating text-to-video generation and
  video-to-text interpretation.
\newblock \emph{arXiv preprint arXiv:2505.12098}, 2025{\natexlab{b}}.

\bibitem[Chen et~al.(2026{\natexlab{b}})Chen, Shao, Lin, Cheng, and
  Chen]{code2video}
Zhenghan Chen, Zekai Shao, Xin Lin, Leting Cheng, and Siming Chen.
\newblock Code2video-compass: A comprehensive benchmark for general-purpose
  code-based video generation across t2v, i2v, and v2v.
\newblock \emph{arXiv preprint arXiv:2610.28416}, 2026{\natexlab{b}}.

\bibitem[Diao et~al.(2026)Diao, Xu, Yang, Ma, Chen, Chen, Jiang, Liu, Zhang,
  Fu, Wang, Zhang, Fan, Li, Li, Wang, Zheng, Wen, Gao, Zhang, Xu, Liang, and
  Ma]{vibevideobench}
Muxi Diao, Wenbin Xu, Lele Yang, Xuyang Ma, Yuzhe Chen, Jiankang Chen, Kaiyu
  Jiang, Changyi Liu, Haoyu Zhang, Hongyi Fu, Jianxiong Wang, Tianke Zhang,
  Haonan Fan, Yingxin Li, Bingyi Li, Xu~Wang, Xuanyu Zheng, Bin Wen, Tingting
  Gao, Wentao Zhang, Weiran Xu, Kongming Liang, and Zhanyu Ma.
\newblock Vibevideobench: Evaluating multimodal agents on code-driven video
  generation.
\newblock \emph{arXiv preprint arXiv:2610.35864}, 2026.

\bibitem[Xu et~al.(2026)Xu, Zhu, Li, Tian, Zhao, Liu, Jia, Chen, Yu, Cai, Qin,
  Wei, and Tan]{studiobench}
Xinglong Xu, Yuxia Zhu, Siyuan Li, Lixu Tian, Xiaofei Zhao, Yuxin Liu, Caijun
  Jia, Jintao Chen, Bihui Yu, Alden Cai, Asher Qin, Jingxuan Wei, and Cheng
  Tan.
\newblock Studiobench: Benchmarking agentic multimodal large language models
  for productive audiovisual creation.
\newblock \emph{arXiv preprint arXiv:2611.28902}, 2026.

\bibitem[Yang et~al.(2025)Yang, Fan, Sun, Li, Zeng, Han, Zhai, Liu, Cao, and
  Zha]{videogeneval}
Yuhang Yang, Ke~Fan, Shangkun Sun, Hongxiang Li, Ailing Zeng, FeiLin Han, Wei
  Zhai, Wei Liu, Yang Cao, and Zheng-Jun Zha.
\newblock Videogen-eval: Agent-based system for video generation evaluation.
\newblock \emph{arXiv preprint arXiv:2503.23452}, 2025.

\bibitem[Kushwaha et~al.(2026)Kushwaha, Nag, Tian, and Kulkarni]{objectwiper}
Saksham~Singh Kushwaha, Sayan Nag, Yapeng Tian, and Kuldeep Kulkarni.
\newblock Object-wiper : Training-free object and associated effect removal in
  videos.
\newblock \emph{arXiv preprint arXiv:2601.06391}, 2026.

\bibitem[Liu et~al.(2025)Liu, Li, Chen, Wu, Zheng, Ji, Zhou, Luo, Liu, Fei, and
  Chua]{javisdit}
Kai Liu, Wei Li, Lai Chen, Shengqiong Wu, Yanhao Zheng, Jiayi Ji, Fan Zhou,
  Jiebo Luo, Ziwei Liu, Hao Fei, and Tat-Seng Chua.
\newblock Javisdit: Joint audio-video diffusion transformer with hierarchical
  spatio-temporal prior synchronization.
\newblock \emph{arXiv preprint arXiv:2503.23377}, 2025.

\bibitem[Duan et~al.(2025)Duan, Yu, Chen, Fei-Fei, and Wu]{worldscore}
Haoyi Duan, Hong-Xing Yu, Sirui Chen, Li~Fei-Fei, and Jiajun Wu.
\newblock Worldscore: A unified evaluation benchmark for world generation.
\newblock \emph{arXiv preprint arXiv:2504.00983}, 2025.

\bibitem[Li et~al.(2025{\natexlab{a}})Li, Pan, Luan, Gao, and Alahi]{svi}
Wuyang Li, Wentao Pan, Po-Chien Luan, Yang Gao, and Alexandre Alahi.
\newblock Stable video infinity: Infinite-length video generation with error
  recycling.
\newblock \emph{arXiv preprint arXiv:2510.09212}, 2025{\natexlab{a}}.

\bibitem[Li et~al.(2025{\natexlab{b}})Li, Xie, Wu, Zhang, and Wang]{five}
Minghan Li, Chenxi Xie, Yichen Wu, Lei Zhang, and Mengyu Wang.
\newblock Five: A fine-grained video editing benchmark for evaluating emerging
  diffusion and rectified flow models.
\newblock \emph{arXiv preprint arXiv:2503.13684}, 2025{\natexlab{b}}.
\newblock ICCV 2025.

\bibitem[Chen et~al.(2024)Chen, Chen, Zhang, Huang, and Xie]{editboard}
Yupeng Chen, Penglin Chen, Xiaoyu Zhang, Yixian Huang, and Qian Xie.
\newblock Editboard: Towards a comprehensive evaluation benchmark for
  text-based video editing models.
\newblock \emph{arXiv preprint arXiv:2409.09668}, 2024.

\bibitem[Chen et~al.(2025)Chen, Zhang, Hu, Zeng, Xue, He, Wang, Liu, Hu, and
  Yan]{ivebench}
Yinan Chen, Jiangning Zhang, Teng Hu, Yuxiang Zeng, Zhucun Xue, Qingdong He,
  Chengjie Wang, Yong Liu, Xiaobin Hu, and Shuicheng Yan.
\newblock Ivebench: Modern benchmark suite for instruction-guided video editing
  assessment.
\newblock \emph{arXiv preprint arXiv:2510.11647}, 2025.

\bibitem[Jiang et~al.(2026{\natexlab{c}})Jiang, Wu, Pei, Wang, Wu, and
  Cai]{unieditbench}
Lifan Jiang, Tianrun Wu, Yuhang Pei, Chenyang Wang, Boxi Wu, and Deng Cai.
\newblock Unieditbench: A unified and cost-effective benchmark for image and
  video editing via distilled mllms.
\newblock \emph{arXiv preprint arXiv:2604.15871}, 2026{\natexlab{c}}.

\bibitem[Gao et~al.(2026{\natexlab{b}})Gao, Jiang, Liu, Chen, Yang, Yang, Wu,
  Yu, Zheng, Wang, Zhang, Yang, Wang, Yin, and Tu]{vefxbench}
Xiangbo Gao, Sicong Jiang, Bangya Liu, Xinghao Chen, Minglai Yang, Siyuan Yang,
  Mingyang Wu, Jiongze Yu, Qi~Zheng, Haozhi Wang, Jiayi Zhang, Jie Yang, Zihan
  Wang, Qing Yin, and Zhengzhong Tu.
\newblock Vefx-bench: A holistic benchmark for generic video editing and visual
  effects.
\newblock \emph{arXiv preprint arXiv:2604.16272}, 2026{\natexlab{b}}.

\bibitem[Miao et~al.(2026)Miao, Feng, Lu, Yan, Qi, Zhang, Liu, Chen, and
  Zhao]{omnieditbench}
Chenxuan Miao, Yutong Feng, Yi~Lu, Yunfeng Yan, Donglian Qi, Shiwei Zhang,
  Yu~Liu, Xi~Chen, and Hengshuang Zhao.
\newblock Omniedit-bench: A comprehensive benchmark for instruction-based video
  editing.
\newblock \emph{arXiv preprint arXiv:2608.05049}, 2026.

\bibitem[Zhou et~al.(2026)Zhou, Lai, Wang, Yang, Xing, Yang, Dai, Qiu, and
  Luo]{avgenbench}
Ziwei Zhou, Zeyuan Lai, Rui Wang, Yifan Yang, Zhen Xing, Yuqing Yang, Qi~Dai,
  Lili Qiu, and Chong Luo.
\newblock Avgen-bench: A task-driven benchmark for multi-granular evaluation of
  text-to-audio-video generation.
\newblock \emph{arXiv preprint arXiv:2604.08540}, 2026.

\bibitem[Inbasekar et~al.(2026)Inbasekar, Rom, and Shlomovits]{worldjen}
Karthik Inbasekar, Guy Rom, and Omer Shlomovits.
\newblock Worldjen: An end-to-end multi-dimensional benchmark for generative
  video models.
\newblock \emph{arXiv preprint arXiv:2605.03475}, 2026.

\bibitem[Han et~al.(2025)Han, Li, Chen, Yuan, Wu, Leong, Du, Fu, Li, Zhang,
  Zhang, jia Li, and Ni]{videobench}
Hui Han, Siyuan Li, Jiaqi Chen, Yiwen Yuan, Yuling Wu, Chak~Tou Leong, Hanwen
  Du, Junchen Fu, Youhua Li, Jie Zhang, Chi Zhang, Li~jia Li, and Yongxin Ni.
\newblock Video-bench: Human-aligned video generation benchmark.
\newblock \emph{arXiv preprint arXiv:2504.04907}, 2025.

\bibitem[Bai et~al.(2025{\natexlab{b}})Bai, Ci, and Shou]{ipvbench}
Zechen Bai, Hai Ci, and Mike~Zheng Shou.
\newblock Impossible videos.
\newblock \emph{arXiv preprint arXiv:2503.14378}, 2025{\natexlab{b}}.

\bibitem[Silcock and L{\"o}we()]{agenticclustering}
Emily Silcock and Simon L{\"o}we.
\newblock agentic-clustering: Iterative agentic discovery of natural clusters
  in text corpora.
\newblock \url{https://github.com/emilysilcock/agentic-clustering}.
\newblock MIT License. Accessed 2026-12-22.

\bibitem[tdr()]{tdrcluster}
Tdrcluster: Dynamic intent taxonomy induction for unlabeled queries.
\newblock \url{https://github.com/haroos/TDRCluster}.
\newblock Accessed 2026-12-22.

\bibitem[Zheng et~al.(2023)Zheng, Chiang, Sheng, Zhuang, Wu, Zhuang, Lin, Li,
  Li, Xing, Zhang, Gonzalez, and Stoica]{mtbench}
Lianmin Zheng, Wei-Lin Chiang, Ying Sheng, Siyuan Zhuang, Zhanghao Wu, Yonghao
  Zhuang, Zi~Lin, Zhuohan Li, Dacheng Li, Eric~P. Xing, Hao Zhang, Joseph~E.
  Gonzalez, and Ion Stoica.
\newblock Judging llm-as-a-judge with mt-bench and chatbot arena.
\newblock \emph{arXiv preprint arXiv:2306.05685}, 2023.

\bibitem[Wang(2026)]{vidroutebench}
Dayu Wang.
\newblock Vidroutebench: A benchmark for budgeted video-generation routing.
\newblock \emph{arXiv preprint arXiv:2611.28099}, 2026.
\newblock v2, 26 Nov 2026.

\end{thebibliography}

\clearpage
\appendix
\makeatletter
\renewcommand{\@seccntformat}[1]{Appendix~\csname the#1\endcsname:\quad}
\makeatother

\section{Models in the Snapshot}
\label{app:models}

Every number in this paper --- the body figures and the appendix tables alike --- comes from one snapshot of the production pool, 2026-12-22, scored by the median of the three judges.

\paragraph{The judges.}
The three judges of Section~\ref{sec:suite} are Doubao-Seed-2.1-Lite, Qwen3.8-Omni-Flash and Gemini 3.8 Flash. Two of them are built by providers whose video models this benchmark evaluates --- the first by the maker of the Seedance series, the second by the maker of wan3.0 and happywan --- and the third by a provider with no model in the evaluated set, which is what makes it the reference in the judge--vendor check of Section~\ref{sec:alignment}. All three must return a verdict for a unit to count.

\paragraph{Unit floors and cut-offs.}
The body figures report a rate only where at least 30 units stand behind it --- per model per cell --- and leave the cell blank otherwise. The per-industry figures omit industries below 1,000 units. Fifty-three scenario pairs have all seven models above the floor; the ten largest carry 31,571 to 52,927 units and the ten smallest 1,048 to 5,496, which is the volume gap the body's low-volume remark refers to.

\section{Industry Distribution}
\label{app:industry}

Table~\ref{tab:industry} gives the industry distribution of the production-sampled dataset. The concentration is real and shapes what a per-industry achievement rate can mean: the two drama formats alone account for a third of all scored cases, while twelve industries fall below one percent each.

\begin{table}[!ht]
\centering
\caption{Industry distribution of the production-sampled dataset, by scored unit. A unit is one case scored under one model, so the counts sum to the scored units of Table~\ref{tab:models} less the units that carry no industry label.}
\label{tab:industry}
\small
\begin{tabular}{lrrlrr}
\toprule
Industry & Units & Share & Industry & Units & Share \\
\midrule
Live-action drama & 24,340 & 17.21\% & Sports \& fitness & 1,471 & 1.04\% \\
Comic drama & 22,895 & 16.19\% & Machinery & 1,126 & 0.80\% \\
Beauty \& skincare & 12,857 & 9.09\% & News \& agriculture & 965 & 0.68\% \\
Apparel & 12,279 & 8.68\% & Watches \& accessories & 745 & 0.53\% \\
Food \& beverage & 9,364 & 6.62\% & Books \& stationery & 608 & 0.43\% \\
Health & 9,191 & 6.50\% & Paid knowledge & 562 & 0.40\% \\
Personal \& home care & 5,951 & 4.21\% & Beauty services & 547 & 0.39\% \\
General merchandise & 4,853 & 3.43\% & Produce & 532 & 0.38\% \\
Travel \& hospitality & 4,160 & 2.94\% & Education & 512 & 0.36\% \\
Baby \& pet & 3,248 & 2.30\% & Legal \& finance & 495 & 0.35\% \\
Enterprise services & 3,181 & 2.25\% & Leisure & 491 & 0.35\% \\
Footwear \& bags & 2,718 & 1.92\% & Events \& banquets & 350 & 0.25\% \\
Appliances \& furniture & 2,343 & 1.66\% & Local services & 326 & 0.23\% \\
Medical devices & 2,191 & 1.55\% & Real estate & 296 & 0.21\% \\
Consumer electronics & 2,130 & 1.51\% & Logistics & 178 & 0.13\% \\
Building materials & 1,967 & 1.39\% & Automotive & 1,842 & 1.30\% \\
Gaming & 1,745 & 1.23\% & Sports \& toys & 1,582 & 1.12\% \\
Dining & 1,550 & 1.10\% & Jewelry & 1,537 & 1.09\% \\
\bottomrule
\end{tabular}
\end{table}

\section{Application-Scenario Taxonomy}
\label{app:taxonomy}

Table~\ref{tab:family} gives the application-scenario side of the same snapshot. Every one of the 130+ mined fine cells is hit, and a scored unit hits several families at once, so the shares sum to more than 100\%. Scenario labels reach 132,024 of the 141,470 scored units; the rest are still unlabelled and carry no scenario, so they appear in no per-scenario figure.

\begin{table}[!ht]
\centering
\caption{Application-scenario distribution of the production-sampled dataset, by requirement family. The eleven families are the mined major categories and the fine cells the minor ones. A scored unit hits several families, so the shares sum to more than 100\%. Cells counts the taxonomy's own fine cells for that family, all of which are hit. Shares are of the 132,024 labelled units.}
\label{tab:family}
\small
\begin{tabular}{llrrr}
\toprule
 & Requirement family & Cells & Hits & Share \\
\midrule
    L & Visual aesthetics & 28 & 424,108 & 321.24\% \\
    K & Subject action & 18 & 267,492 & 202.61\% \\
    I & Camera movement & 26 & 234,788 & 177.84\% \\
    C & Anchor bridging & 8 & 116,699 & 88.39\% \\
    D & Talking-head delivery & 12 & 110,216 & 83.48\% \\
    F & Physical product demo & 6 & 94,039 & 71.23\% \\
    E & Non-dialogue narrative & 5 & 88,274 & 66.86\% \\
    A & Pixel editing & 10 & 55,270 & 41.86\% \\
    H & Ambient static display & 7 & 53,393 & 40.44\% \\
    G & Non-photoreal process & 7 & 43,357 & 32.84\% \\
    B & Skeleton replication & 8 & 30,113 & 22.81\% \\
\bottomrule
\end{tabular}
\end{table}

\clearpage
{\small
\begin{longtable}{@{}lp{0.60\textwidth}rr@{}}
\caption{The 130+ fine cells of the mined taxonomy, grouped by requirement family; every one is hit in the snapshot. Hits count (scored unit, fine cell) pairs, so a unit contributes one hit per cell it hits, and the shares are of the 132,024 labelled units.}
\label{tab:cells}\\
\toprule
 & Fine cell & Hits & Share \\
\midrule
\endfirsthead
\toprule
 & Fine cell & Hits & Share \\
\midrule
\endhead
\midrule
\multicolumn{4}{r}{\emph{continued}}\\
\endfoot
\bottomrule
\endlastfoot
A & A8 Three or more concurrent edit types & 12,013 & 9.10\% \\
A & A4 Multi-object replacement, interaction recomputed & 9,787 & 7.41\% \\
A & A6 Erase or overlay a symbol layer & 9,728 & 7.37\% \\
A & A9 In-place effect, material or style rewrite & 7,654 & 5.80\% \\
A & A7 Entity add or remove with attribute rewrite & 5,624 & 4.26\% \\
A & A2 Single-object replacement, strong freeze & 3,353 & 2.54\% \\
A & A1 Single-object replacement, weak freeze & 2,695 & 2.04\% \\
A & A5 Person or face swap with re-dubbed lines & 2,360 & 1.79\% \\
A & A3 Multi-object replacement, independent regions & 1,792 & 1.36\% \\
A & A10 Frame-locked audio-track or voice-over change only & 263 & 0.20\% \\
B & B5 Cross-style skeleton replication & 12,213 & 9.25\% \\
B & B1 Full-dimension 1:1, isomorphic appearance & 9,657 & 7.31\% \\
B & B2 Full-dimension replication, same action & 4,051 & 3.07\% \\
B & B3 Action and camera replication only, single-asset recast & 1,972 & 1.49\% \\
B & B4 Multi-asset commerce remake & 1,526 & 1.16\% \\
B & B6 Camera borrowed only, free content & 450 & 0.34\% \\
B & B8 Temporal-skeleton replication with duration change & 205 & 0.16\% \\
B & B7 Cross-language replication with lip matching & 39 & 0.03\% \\
C & C4 Multi-image division of labour & 60,753 & 46.02\% \\
C & C1 Single-frame start, frozen list & 30,431 & 23.05\% \\
C & C5 Dual anchor across a cut & 11,899 & 9.01\% \\
C & C8 Episode continuation, end-state calibration & 7,208 & 5.46\% \\
C & C6 Composition preserved, micro-motion or push & 1,714 & 1.30\% \\
C & C3 First and last frame pinned, interpolated & 1,624 & 1.23\% \\
C & C2 Single-frame start, soft inheritance & 1,616 & 1.22\% \\
C & C7 Single-image scene anchor, spatial camera move & 1,439 & 1.09\% \\
D & D10 Verbatim in a non-common language & 17,288 & 13.09\% \\
D & D6 Two speakers alternating, verbatim & 16,576 & 12.56\% \\
D & D2 Talking head with a product-operation chain & 16,411 & 12.43\% \\
D & D11 Verbatim script with cloned voice, dual anchor & 12,758 & 9.66\% \\
D & D1 Single speaker, near-static talking head & 12,434 & 9.42\% \\
D & D13 Talking head with a layered emotional arc & 11,875 & 8.99\% \\
D & D12 Off-screen voice question and answer & 9,180 & 6.95\% \\
D & D8 Three or more speakers (in-scene ensemble plus on-camera panel) & 5,008 & 3.79\% \\
D & D3 Talking head while walking & 3,797 & 2.88\% \\
D & D4 Talking head while eating & 3,673 & 2.78\% \\
D & D5 Talking head under heavy physical exertion & 804 & 0.61\% \\
D & D7 Two speakers alternating, implicitly fully locked & 416 & 0.32\% \\
E & E5 Multi-character storyboard consistency & 40,808 & 30.91\% \\
E & E4 Non-dialogue emotional performance & 22,686 & 17.18\% \\
E & E1 Non-dialogue action or scene narrative & 20,512 & 15.54\% \\
E & E2 Off-screen narration driving a character story & 3,413 & 2.59\% \\
E & E3 Single-character monologue drama & 858 & 0.65\% \\
F & F2 Product display, label and structure fidelity & 31,643 & 23.97\% \\
F & F1 Physical demo, material response & 23,138 & 17.53\% \\
F & F5 Step-by-step operation demo chain & 15,624 & 11.83\% \\
F & F4 Multi-view, multi-SKU or try-on & 12,825 & 9.71\% \\
F & F3 Product display, general presentation & 10,479 & 7.94\% \\
F & F6 Driven by an action-process diagram & 335 & 0.25\% \\
G & G5 2D or 3D animation narrative & 14,396 & 10.90\% \\
G & G1 Material phase change, fluid or micro-mechanism & 8,432 & 6.39\% \\
G & G3 Motion-graphics text forming precisely & 6,311 & 4.78\% \\
G & G6 Live action composited with CG & 4,535 & 3.43\% \\
G & G7 Action spectacle or large-scale set piece & 3,447 & 2.61\% \\
G & G2 Component growth, deconstruction or fly-through & 3,289 & 2.49\% \\
G & G4 UI or design-mockup animation & 2,949 & 2.23\% \\
H & H4 Ambient dynamics pinned & 23,521 & 17.82\% \\
H & H2 Single-point micro-motion, amplitude obeyed & 10,140 & 7.68\% \\
H & H3 Near-static face or expression sequence & 5,584 & 4.23\% \\
H & H7 Unmanned empty-shot camera display & 5,324 & 4.03\% \\
H & H6 Static layout, zone discipline & 3,877 & 2.94\% \\
H & H1 Fully static, zero ghosting micro-motion & 3,047 & 2.31\% \\
H & H5 Micro-motion obeyed to numeric precision & 1,901 & 1.44\% \\
I & I-C1-D Dolly push and pull & 29,111 & 22.05\% \\
I & I-A1 Locked off throughout, zero displacement & 24,684 & 18.70\% \\
I & I-D1 One continuous take, unedited & 22,893 & 17.34\% \\
I & I-H2 Trajectory replication, segment-wise match to a reference video & 21,635 & 16.39\% \\
I & I-B1 Handheld shake amplitude spectrum & 16,576 & 12.56\% \\
I & I-C6 Follow and tracking, subject-led & 13,514 & 10.24\% \\
I & I-E5 Parametric or structured camera specification & 12,136 & 9.19\% \\
I & I-A2 Locked off per shot & 11,507 & 8.72\% \\
I & I-C3 Truck and crane, linear translation & 9,127 & 6.91\% \\
I & I-G1 Shot-size change chain & 7,660 & 5.80\% \\
I & I-H1 Frame anchoring, first and last frame camera and composition locked & 7,624 & 5.77\% \\
I & I-G2 Focus lock and inter-subject transfer & 7,487 & 5.67\% \\
I & I-E4 Over-the-shoulder, shot and reverse shot, axis preserved & 7,162 & 5.42\% \\
I & I-E1 POV, embodied viewpoint (incl.\ selfie subtype) & 6,923 & 5.24\% \\
I & I-C2 Pan and tilt, fixed-point rotation & 6,879 & 5.21\% \\
I & I-B2 Stabilised smooth regime & 5,352 & 4.05\% \\
I & I-D2 One continuous take, in-window motion chain & 4,675 & 3.54\% \\
I & I-C4 Orbit and arc around the subject & 4,540 & 3.44\% \\
I & I-F1 Time remapping & 3,452 & 2.61\% \\
I & I-C1-Z Zoom push and pull & 2,723 & 2.06\% \\
I & I-D3 Motion transition with foreground occlusion & 2,482 & 1.88\% \\
I & I-G3 Subject approaching the camera, lens rush & 2,006 & 1.52\% \\
I & I-E2 Aerial drone regime & 1,865 & 1.41\% \\
I & I-C5 Whip pan and rapid sweep & 1,158 & 0.88\% \\
I & I-C8 Concurrent multi-axis execution & 1,039 & 0.79\% \\
I & I-H3 Rhythm borrowing, camera rhythm only & 587 & 0.44\% \\
K & K6 Grip, reposition, display handling & 43,672 & 33.08\% \\
K & K16 Facial region control, physiological signal phase & 34,348 & 26.02\% \\
K & K10 Whole-body displacement, leap and landing & 32,278 & 24.45\% \\
K & K17 Gesture semantics, hand shaping & 21,961 & 16.63\% \\
K & K13 Pose hold, low-speed control & 17,713 & 13.42\% \\
K & K14 Non-human anatomy in motion, shape conservation & 17,347 & 13.14\% \\
K & K11 Multi-subject displacement, spacing and formation & 14,383 & 10.89\% \\
K & K5 Fabric manipulation, dressing and undressing & 13,186 & 9.99\% \\
K & K2 Opening, twisting, closing mechanisms & 12,638 & 9.57\% \\
K & K18 Interpersonal contact force, sustained contact & 10,870 & 8.23\% \\
K & K15 Oral eating action chain & 7,775 & 5.89\% \\
K & K4 Applying, spreading, surface adhesion & 7,601 & 5.76\% \\
K & K7 Handheld tool work, tool-tip trajectory following & 7,575 & 5.74\% \\
K & K3 Pouring, dispensing, measured transfer & 7,263 & 5.50\% \\
K & K9 Force impact, hit-response chain & 6,710 & 5.08\% \\
K & K19 Object handover between subjects & 5,525 & 4.18\% \\
K & K1 Tearing, cutting, dismantling & 5,135 & 3.89\% \\
K & K12 Dance steps or routine sequence & 1,550 & 1.17\% \\
L & L13 Aspect ratio and cinematic letterbox & 47,746 & 36.16\% \\
L & L4 Light position and lighting-pattern shaping & 41,289 & 31.27\% \\
L & L2 Shot-size grading and framing viewpoint & 38,769 & 29.37\% \\
L & L27 Live-action photographic style (with anti-polish documentary subtype) & 32,135 & 24.34\% \\
L & L18 Surface material and finish reflection & 28,830 & 21.84\% \\
L & L1 Subject placement and frame-zone proportions & 22,762 & 17.24\% \\
L & L7 Source colour temperature & 22,715 & 17.21\% \\
L & L19 Depth-of-field magnitude and background blur (with bokeh sub-tag) & 20,997 & 15.90\% \\
L & L17 Skin realism and retouching boundary & 17,395 & 13.18\% \\
L & L15 Resolution and sharpness (instruction-anchored) & 15,571 & 11.79\% \\
L & L9 Whole-film warm or cool colour direction & 14,558 & 11.03\% \\
L & L29 3D-CG and anime rendering medium & 13,916 & 10.54\% \\
L & L11 Split-toning and grading craft (with primary-colour quota sub-tag) & 11,698 & 8.86\% \\
L & L8 Motivated light, self-consistent across shots & 11,550 & 8.75\% \\
L & L30 Named art style and craft medium (with craft-medium sub-tag) & 9,608 & 7.28\% \\
L & L3 Over-the-shoulder and foreground occlusion layers & 8,954 & 6.78\% \\
L & L6 Light hardness and diffusion & 8,503 & 6.44\% \\
L & L16 Noise, sharpening and artefact control (instruction-anchored) & 8,421 & 6.38\% \\
L & L14 Film stock and grain & 8,364 & 6.34\% \\
L & L32 Named style system and work reference & 7,227 & 5.47\% \\
L & L21 Focal-length specification and perspective compression & 6,909 & 5.23\% \\
L & L23 Extreme macro magnification & 5,520 & 4.18\% \\
L & L24 Tonal key (high-key or low-key) & 4,948 & 3.75\% \\
L & L10 Saturation grading & 4,368 & 3.31\% \\
L & L25 Contrast and shadow/highlight gradation & 4,195 & 3.18\% \\
L & L20 Focus allocation and sharp/soft layering & 3,221 & 2.44\% \\
L & L5 Key and fill hierarchy, lighting ratio & 2,228 & 1.69\% \\
L & L26 Exposure offset and stop control & 1,757 & 1.33\% \\
\end{longtable}
}

\section{Achievement by Scenario Pair}
\label{app:pairrates}

Table~\ref{tab:pairrates} gives the achievement rate for every scenario pair in the snapshot, by envelope tier. The body reports the ten highest-volume pairs of the three tiers it draws figures from; this is the whole table.

{\small
\begin{longtable}{@{}lrrrrrrrr@{}}
\caption{Task achievement rate (\%) for every scenario pair in the snapshot, by envelope tier. A blank cell is a model below the unit floor of 30 units in that cell. \emph{Units} is the total across the models reported in that row.}\label{tab:pairrates}\\
\toprule
Scenario pair & Units & H3 & kling-4 & magi-2 & happywan & sd20 & wan3.0 & sd25 \\
\midrule
\endfirsthead
\toprule
Scenario pair & Units & H3 & kling-4 & magi-2 & happywan & sd20 & wan3.0 & sd25 \\
\midrule
\endhead
\bottomrule
\endfoot
\multicolumn{9}{@{}l}{\itshape One to ten reference assets, 15\,s or less}\\*
Anchor bridging + Subject action & 52,927 & 24.1 & 28.3 & 40.8 & 47.3 & 25.2 & 25.5 & 30.0 \\
Anchor bridging + Camera movement & 52,729 & 26.7 & 29.1 & 41.4 & 49.0 & 24.4 & 25.7 & 28.7 \\
Anchor bridging + Aesthetics & 49,468 & 26.5 & 28.7 & 39.8 & 48.4 & 24.7 & 25.3 & 29.5 \\
Camera movement + Subject action & 48,453 & 24.0 & 27.0 & 33.4 & 46.7 & 23.9 & 23.5 & 28.6 \\
Camera movement + Aesthetics & 47,289 & 26.4 & 28.0 & 31.5 & 48.0 & 24.0 & 24.2 & 28.1 \\
Subject action + Aesthetics & 46,791 & 23.1 & 28.0 & 31.9 & 46.6 & 24.4 & 24.1 & 29.0 \\
Anchor bridging + Product demo & 34,968 & 28.7 & 28.7 & 44.7 & 48.3 & 25.7 & 27.0 & 31.7 \\
Product demo + Subject action & 33,239 & 28.5 & 27.9 & 43.8 & 47.1 & 25.6 & 25.6 & 32.0 \\
Anchor bridging + Talking-head & 32,522 & 18.4 & 22.3 & 47.6 & 45.9 & 24.9 & 25.6 & 29.5 \\
Talking-head + Subject action & 31,571 & 17.9 & 22.2 & 46.2 & 43.8 & 25.0 & 25.2 & 29.2 \\
Product demo + Camera movement & 31,093 & 28.3 & 28.4 & 44.5 & 47.2 & 24.6 & 25.2 & 30.0 \\
Product demo + Aesthetics & 29,584 & 28.6 & 28.5 & 43.8 & 47.5 & 25.4 & 25.5 & 31.6 \\
Talking-head + Camera movement & 28,708 & 17.8 & 20.8 & 48.6 & 45.4 & 23.1 & 23.5 & 28.5 \\
Talking-head + Aesthetics & 27,222 & 17.5 & 21.3 & 47.0 & 44.9 & 23.1 & 23.9 & 28.8 \\
Non-dialogue + Subject action & 25,542 & 20.0 & 22.2 & 26.8 & 43.7 & 22.1 & 21.7 & 25.3 \\
Anchor bridging + Non-dialogue & 24,977 & 19.5 & 22.3 & 33.6 & 44.7 & 21.7 & 22.3 & 25.2 \\
Non-dialogue + Aesthetics & 24,280 & 19.1 & 22.1 & 23.3 & 44.0 & 22.2 & 20.8 & 24.7 \\
Non-dialogue + Camera movement & 23,734 & 19.8 & 20.2 & 24.3 & 44.1 & 21.4 & 20.3 & 23.8 \\
Talking-head + Product demo & 20,469 & 23.8 & 22.1 & 40.7 & 44.8 & 25.4 & 25.5 & 30.3 \\
Anchor bridging + Ambient static & 15,120 & 29.7 & 27.9 & 39.3 & 49.1 & 25.4 & 24.5 & 24.8 \\
Ambient static + Camera movement & 14,960 & 29.9 & 27.9 & 31.0 & 48.8 & 24.6 & 22.4 & 23.9 \\
Ambient static + Aesthetics & 14,664 & 29.1 & 27.1 & 29.1 & 47.3 & 24.7 & 23.6 & 24.3 \\
Anchor bridging + Non-photoreal & 13,690 & 25.3 & 22.5 & 37.2 & 42.8 & 18.8 & 22.8 & 23.7 \\
Ambient static + Subject action & 12,971 & 22.2 & 24.4 & 28.4 & 44.6 & 24.2 & 20.0 & 23.3 \\
Talking-head + Non-dialogue & 12,763 & 12.8 & 17.4 & 40.1 & 39.4 & 18.8 & 21.6 & 24.9 \\
Non-photoreal + Camera movement & 12,688 & 23.8 & 20.1 & 31.5 & 41.9 & 17.8 & 19.2 & 22.4 \\
Non-photoreal + Aesthetics & 12,671 & 23.4 & 21.9 & 30.5 & 42.1 & 17.4 & 20.8 & 22.5 \\
Non-photoreal + Subject action & 12,343 & 23.5 & 21.6 & 31.7 & 40.9 & 17.3 & 20.7 & 23.5 \\
Non-dialogue + Product demo & 11,908 & 21.7 & 21.7 & 38.4 & 44.2 & 23.0 & 22.6 & 27.5 \\
Pixel editing + Anchor bridging & 9,070 & 24.3 & 22.6 & 22.1 & 43.6 & 22.8 & 30.5 & 26.8 \\
Pixel editing + Camera movement & 8,790 & 26.4 & 24.4 & 15.8 & 45.2 & 22.4 & 29.2 & 26.5 \\
Non-dialogue + Ambient static & 7,997 & 18.6 & 17.9 & 21.9 & 42.2 & 22.5 & 18.7 & 19.8 \\
Skeleton replication + Camera movement & 7,713 & 30.1 & 26.5 & 13.2 & 44.7 & 21.3 & 26.6 & 23.4 \\
Non-dialogue + Non-photoreal & 7,425 & 15.7 & 18.0 & 26.5 & 41.2 & 12.0 & 18.3 & 18.9 \\
Product demo + Non-photoreal & 7,039 & 25.6 & 22.8 & 41.4 & 38.5 & 20.4 & 22.4 & 27.3 \\
Product demo + Ambient static & 6,942 & 28.9 & 29.4 & 44.7 & 46.5 & 27.2 & 23.2 & 27.2 \\
Skeleton replication + Anchor bridging & 6,732 & 29.1 & 24.8 & 18.4 & 43.4 & 25.1 & 26.2 & 23.9 \\
Talking-head + Non-photoreal & 6,155 & 18.6 & 16.7 & 43.9 & 35.4 & 15.7 & 21.0 & 22.9 \\
Skeleton replication + Aesthetics & 5,946 & 28.7 & 22.6 & 12.3 & 43.7 & 20.6 & 21.4 & 23.8 \\
Talking-head + Ambient static & 5,737 & 14.8 & 18.1 & 44.6 & 43.2 & 15.9 & 18.4 & 22.5 \\
Pixel editing + Skeleton replication & 5,598 & 28.5 & 22.8 & 12.7 & 44.2 & 24.5 & 29.2 & 25.0 \\
Pixel editing + Subject action & 5,584 & 24.0 & 18.6 & 14.0 & 41.6 & 20.7 & 20.2 & 28.5 \\
Skeleton replication + Subject action & 5,510 & 30.6 & 22.3 & 12.9 & 42.5 & 16.3 & 20.8 & 23.1 \\
Pixel editing + Aesthetics & 5,496 & 23.8 & 19.0 & 12.8 & 43.8 & 22.3 & 21.1 & 30.7 \\
Non-photoreal + Ambient static & 5,086 & 26.6 & 20.5 & 28.3 & 40.3 & 17.1 & 20.5 & 21.0 \\
Pixel editing + Product demo & 4,404 & 25.6 & 19.9 & 50.9 & 41.8 & 21.1 & 26.3 & 23.4 \\
Skeleton replication + Product demo & 3,651 & 25.1 & 23.9 & 34.5 & 44.3 & 17.9 & 26.5 & 21.0 \\
Pixel editing + Talking-head & 3,486 & 23.3 & 24.2 & 41.5 & 37.3 & 20.2 & 16.6 & 24.2 \\
Skeleton replication + Non-dialogue & 2,804 & 32.6 & 21.7 & 9.0 & 41.7 & 18.6 & 17.5 & 22.7 \\
Skeleton replication + Talking-head & 2,085 & 24.6 & 23.7 & 47.0 & 41.6 & 14.3 & 17.6 & 23.2 \\
Pixel editing + Non-dialogue & 2,039 & 19.2 & 16.9 & 8.3 & 42.2 & 19.6 & 16.9 & 29.9 \\
Skeleton replication + Ambient static & 1,270 & 35.6 &  & 9.3 & 41.2 & 23.1 & 17.6 & 24.1 \\
Skeleton replication + Non-photoreal & 1,122 & 24.3 & 9.7 & 14.0 & 37.6 & 14.9 & 8.3 & 22.7 \\
Pixel editing + Ambient static & 1,074 & 29.5 &  & 8.0 & 41.7 & 22.1 & 15.7 & 20.0 \\
Pixel editing + Non-photoreal & 1,048 & 25.3 & 12.9 & 14.1 & 37.1 & 22.2 & 14.4 & 23.7 \\
\midrule
\multicolumn{9}{@{}l}{\itshape T2V --- no reference asset, 15\,s or less}\\*
Camera movement + Aesthetics & 24,803 & 47.5 & 42.2 & 62.6 & 55.2 & 36.0 & 32.5 & 34.4 \\
Camera movement + Subject action & 21,806 & 43.8 & 41.7 & 53.7 & 50.3 & 36.7 & 30.3 & 33.0 \\
Subject action + Aesthetics & 21,211 & 43.3 & 40.4 & 56.4 & 52.3 & 38.2 & 33.2 & 36.7 \\
Ambient static + Camera movement & 13,601 & 48.5 & 45.1 & 73.2 & 59.7 & 28.1 & 26.4 & 35.2 \\
Ambient static + Aesthetics & 13,107 & 47.9 & 43.4 & 72.9 & 59.6 & 33.6 & 25.5 & 38.7 \\
Anchor bridging + Camera movement & 10,623 & 38.7 & 43.4 & 41.5 & 36.7 &  & 33.3 & 18.8 \\
Non-dialogue + Subject action & 10,489 & 46.6 & 36.3 & 50.5 & 46.4 & 30.5 & 29.9 & 32.8 \\
Non-dialogue + Aesthetics & 10,428 & 47.5 & 35.8 & 48.5 & 48.5 & 29.5 & 29.4 & 30.4 \\
Non-dialogue + Camera movement & 10,215 & 47.9 & 36.1 & 47.0 & 43.2 & 29.7 & 26.7 & 27.9 \\
Ambient static + Subject action & 10,168 & 41.9 & 40.4 & 54.5 & 47.9 & 32.2 & 21.5 & 34.0 \\
Product demo + Camera movement & 10,005 & 48.8 & 40.8 & 66.9 & 52.2 & 32.8 & 21.9 & 32.0 \\
Product demo + Aesthetics & 9,826 & 48.5 & 40.3 & 55.4 & 52.7 & 33.3 & 25.3 & 35.1 \\
Anchor bridging + Subject action & 9,559 & 36.9 & 41.4 & 34.1 & 35.1 &  & 35.3 & 22.6 \\
Anchor bridging + Aesthetics & 9,441 & 38.9 & 40.8 & 40.4 & 41.5 &  & 34.3 & 20.6 \\
Product demo + Subject action & 8,704 & 47.2 & 39.0 & 42.7 & 48.5 & 33.3 & 27.9 & 37.3 \\
Non-photoreal + Aesthetics & 7,262 & 37.7 & 34.8 & 55.1 & 48.9 & 29.8 & 29.6 & 29.4 \\
Non-photoreal + Camera movement & 6,872 & 38.5 & 34.4 & 51.5 & 45.7 & 28.9 & 25.0 & 25.4 \\
Talking-head + Aesthetics & 6,682 & 32.3 & 40.6 & 51.3 & 49.3 & 41.5 & 42.1 & 39.8 \\
Talking-head + Camera movement & 6,654 & 32.6 & 43.1 & 51.4 & 41.1 & 38.3 & 40.8 & 36.8 \\
Talking-head + Subject action & 6,486 & 33.1 & 41.2 & 50.0 & 44.9 & 41.2 & 40.4 & 39.2 \\
Non-photoreal + Subject action & 5,694 & 37.7 & 32.7 & 50.0 & 43.9 & 25.0 & 28.9 & 29.1 \\
Product demo + Ambient static & 5,398 & 45.8 & 42.8 & 78.9 & 57.7 & 26.9 & 19.5 & 39.7 \\
Anchor bridging + Non-dialogue & 5,081 & 36.4 & 35.9 & 25.0 &  &  &  & 20.6 \\
Non-dialogue + Ambient static & 4,540 & 47.5 & 37.1 & 51.4 & 42.5 & 25.5 & 20.5 & 26.3 \\
Anchor bridging + Product demo & 4,152 & 41.8 & 39.8 &  &  &  &  &  \\
Anchor bridging + Ambient static & 4,016 & 39.4 & 43.7 &  & 45.2 &  &  &  \\
Non-dialogue + Non-photoreal & 3,694 & 44.1 & 32.0 & 43.2 & 38.1 & 17.9 & 28.2 & 21.1 \\
Non-photoreal + Ambient static & 3,546 & 38.7 & 35.8 & 53.5 & 46.0 & 34.5 & 19.4 & 29.5 \\
Non-dialogue + Product demo & 3,544 & 48.9 & 30.8 & 42.4 & 37.6 & 24.2 & 19.3 & 26.3 \\
Anchor bridging + Talking-head & 3,364 & 35.5 & 42.3 & 42.6 &  &  &  &  \\
Pixel editing + Camera movement & 3,054 & 26.0 & 35.8 &  &  &  &  &  \\
Pixel editing + Aesthetics & 2,956 & 26.0 & 36.8 &  &  &  &  &  \\
Anchor bridging + Non-photoreal & 2,828 & 44.9 & 32.2 &  &  &  &  &  \\
Product demo + Non-photoreal & 2,821 & 38.1 & 29.0 & 38.7 & 43.2 & 27.0 & 28.9 & 21.5 \\
Talking-head + Non-dialogue & 2,671 & 34.2 & 33.2 & 37.9 & 40.4 & 31.4 & 35.9 & 30.1 \\
Pixel editing + Subject action & 2,596 & 26.3 & 38.0 &  &  &  &  &  \\
Talking-head + Ambient static & 2,270 & 26.3 & 29.9 &  & 43.3 & 28.2 & 26.7 & 34.5 \\
Pixel editing + Ambient static & 1,680 & 24.1 & 42.6 &  &  &  &  &  \\
Pixel editing + Talking-head & 1,604 & 22.6 & 38.9 &  &  &  &  &  \\
Talking-head + Product demo & 1,580 & 36.6 & 33.5 &  & 44.1 & 27.1 & 35.2 & 39.3 \\
Talking-head + Non-photoreal & 1,162 & 30.0 & 32.2 & 36.4 & 43.5 & 19.2 & 33.7 & 28.2 \\
Pixel editing + Non-dialogue & 732 & 32.7 & 43.8 &  &  &  &  &  \\
Pixel editing + Product demo & 471 & 27.5 & 42.1 &  &  &  &  &  \\
Pixel editing + Anchor bridging & 427 &  & 37.7 &  &  &  &  &  \\
Skeleton replication + Camera movement & 401 &  & 25.9 &  &  &  &  &  \\
Skeleton replication + Anchor bridging & 342 &  & 27.2 &  &  &  &  &  \\
Skeleton replication + Subject action & 342 &  & 28.9 &  &  &  &  &  \\
Skeleton replication + Aesthetics & 322 &  & 30.1 &  &  &  &  &  \\
Pixel editing + Non-photoreal & 259 & 30.8 & 39.6 &  &  &  &  &  \\
Pixel editing + Skeleton replication & 186 &  & 22.0 &  &  &  &  &  \\
Skeleton replication + Non-dialogue & 144 &  & 28.5 &  &  &  &  &  \\
Skeleton replication + Product demo & 108 &  & 34.3 &  &  &  &  &  \\
Skeleton replication + Talking-head & 63 &  & 23.8 &  &  &  &  &  \\
Skeleton replication + Non-photoreal & 63 &  & 28.6 &  &  &  &  &  \\
Skeleton replication + Ambient static & 55 &  & 38.2 &  &  &  &  &  \\
\midrule
\multicolumn{9}{@{}l}{\itshape One to ten reference assets, more than 15\,s}\\*
Camera movement + Aesthetics & 22,713 &  & 17.3 & 7.1 & 43.3 &  & 17.1 & 25.4 \\
Camera movement + Subject action & 20,773 &  & 17.2 & 7.5 & 43.0 &  & 18.9 & 27.4 \\
Subject action + Aesthetics & 20,552 &  & 18.6 & 7.4 & 43.2 &  & 18.0 & 26.4 \\
Non-dialogue + Aesthetics & 19,564 &  & 14.5 & 6.8 & 42.9 &  & 14.9 & 23.6 \\
Non-dialogue + Camera movement & 19,338 &  & 13.3 & 6.7 & 42.4 &  & 14.0 & 23.3 \\
Non-dialogue + Subject action & 17,551 &  & 13.1 & 6.9 & 42.4 &  & 16.0 & 23.9 \\
Anchor bridging + Subject action & 15,629 &  & 17.4 & 10.6 & 43.3 &  & 20.6 & 28.0 \\
Anchor bridging + Camera movement & 15,254 &  & 17.3 & 9.8 & 43.6 &  & 19.7 & 27.3 \\
Anchor bridging + Aesthetics & 14,963 &  & 18.3 & 9.5 & 43.6 &  & 18.4 & 26.2 \\
Skeleton replication + Camera movement & 13,786 &  & 13.0 & 6.1 & 25.0 &  & 22.1 & 22.2 \\
Skeleton replication + Aesthetics & 13,636 &  & 18.2 & 6.0 & 24.1 &  & 19.4 & 24.6 \\
Skeleton replication + Non-dialogue & 12,550 &  &  & 5.8 & 22.1 &  & 17.1 & 21.2 \\
Anchor bridging + Non-dialogue & 12,169 &  & 13.1 & 8.8 & 42.7 &  & 16.4 & 24.1 \\
Skeleton replication + Subject action & 10,988 &  & 13.9 & 5.9 & 23.7 &  & 21.5 & 23.9 \\
Anchor bridging + Talking-head & 10,053 &  & 16.0 & 34.1 & 46.1 &  & 22.8 & 28.7 \\
Talking-head + Subject action & 9,954 &  & 16.8 & 34.5 & 45.7 &  & 21.2 & 28.7 \\
Talking-head + Camera movement & 8,927 &  & 16.9 & 35.0 & 46.0 &  & 19.8 & 28.2 \\
Pixel editing + Camera movement & 8,766 &  & 16.7 & 6.0 & 27.4 &  & 17.1 & 24.3 \\
Talking-head + Aesthetics & 8,679 &  & 18.0 & 35.7 & 46.1 &  & 18.9 & 26.8 \\
Pixel editing + Aesthetics & 8,572 &  & 21.7 & 5.9 & 24.6 &  & 12.3 & 20.2 \\
Pixel editing + Skeleton replication & 8,444 &  & 13.6 & 5.9 & 23.0 &  &  & 21.4 \\
Ambient static + Aesthetics & 8,425 &  & 17.5 & 6.4 & 40.3 &  & 12.8 & 19.4 \\
Ambient static + Camera movement & 8,378 &  & 15.8 & 6.5 & 40.6 &  & 12.6 & 18.8 \\
Ambient static + Subject action & 7,715 &  & 16.4 & 6.4 & 39.9 &  & 13.7 & 19.9 \\
Non-dialogue + Ambient static & 7,701 &  & 11.8 & 6.2 & 38.2 &  & 12.7 & 17.4 \\
Pixel editing + Non-dialogue & 7,701 &  &  & 5.8 & 20.8 &  & 6.1 & 15.5 \\
Pixel editing + Subject action & 7,039 &  & 20.8 & 5.7 & 24.0 &  & 15.7 & 23.4 \\
Non-photoreal + Aesthetics & 6,671 &  & 14.2 & 8.0 & 34.7 &  & 12.2 & 20.2 \\
Non-photoreal + Camera movement & 6,597 &  & 14.3 & 8.1 & 34.5 &  & 10.7 & 19.7 \\
Non-photoreal + Subject action & 6,461 &  & 13.9 & 8.0 & 34.1 &  & 12.7 & 20.7 \\
Talking-head + Non-dialogue & 6,430 &  & 10.5 & 33.2 & 45.3 &  & 17.2 & 23.7 \\
Anchor bridging + Product demo & 6,363 &  & 16.5 & 30.9 & 47.1 &  & 22.0 & 29.3 \\
Product demo + Subject action & 6,347 &  & 16.3 & 32.9 & 46.6 &  & 21.6 & 29.6 \\
Non-dialogue + Non-photoreal & 6,061 &  & 8.6 & 7.6 & 33.4 &  & 12.4 & 18.6 \\
Skeleton replication + Ambient static & 5,926 &  &  & 5.6 & 17.8 &  &  &  \\
Product demo + Camera movement & 5,712 &  & 15.4 & 32.7 & 47.3 &  & 20.6 & 28.9 \\
Product demo + Aesthetics & 5,464 &  & 17.0 & 31.9 & 47.3 &  & 19.2 & 27.5 \\
Skeleton replication + Anchor bridging & 5,372 &  & 17.2 & 6.3 & 24.6 &  & 20.9 & 22.1 \\
Talking-head + Product demo & 5,338 &  & 15.1 & 35.0 & 47.0 &  & 22.6 & 29.9 \\
Anchor bridging + Non-photoreal & 5,102 &  & 13.5 & 9.9 & 34.8 &  & 12.9 & 20.4 \\
Anchor bridging + Ambient static & 5,024 &  & 15.9 & 7.6 & 41.1 &  & 14.2 & 19.6 \\
Pixel editing + Anchor bridging & 4,005 &  & 24.5 & 6.4 & 27.2 &  & 15.9 & 23.3 \\
Pixel editing + Ambient static & 3,694 &  &  & 5.8 & 29.4 &  &  &  \\
Skeleton replication + Non-photoreal & 3,644 &  &  & 6.2 & 26.8 &  &  & 16.1 \\
Non-dialogue + Product demo & 3,432 &  & 10.4 & 30.7 & 46.2 &  & 17.3 & 24.7 \\
Non-photoreal + Ambient static & 3,225 &  & 10.2 & 6.8 & 33.3 &  & 15.5 & 15.8 \\
Talking-head + Non-photoreal & 2,492 &  & 11.5 & 32.7 & 34.2 &  & 11.5 & 19.1 \\
Pixel editing + Non-photoreal & 2,279 &  &  & 6.1 & 26.4 &  &  & 18.2 \\
Talking-head + Ambient static & 1,947 &  & 13.0 & 31.8 & 40.1 &  & 14.0 & 19.4 \\
Product demo + Non-photoreal & 1,592 &  & 13.3 & 28.7 & 38.2 &  & 13.3 & 22.4 \\
Product demo + Ambient static & 1,283 &  & 16.9 & 23.7 & 42.4 &  & 14.8 & 19.5 \\
Skeleton replication + Talking-head & 544 &  & 12.3 & 26.5 & 24.3 &  & 21.8 & 24.0 \\
Skeleton replication + Product demo & 514 &  & 11.7 & 27.2 & 36.4 &  & 22.3 & 23.6 \\
Pixel editing + Talking-head & 476 &  & 17.0 & 33.3 & 30.5 &  & 15.0 & 24.0 \\
Pixel editing + Product demo & 412 &  & 10.6 & 32.5 & 45.2 &  & 14.9 & 26.3 \\
\midrule
\multicolumn{9}{@{}l}{\itshape T2V --- no reference asset, more than 15\,s}\\*
Camera movement + Aesthetics & 1,287 &  & 26.7 & 40.7 & 50.3 &  & 22.0 & 23.8 \\
Subject action + Aesthetics & 1,282 &  & 28.0 & 40.7 & 44.6 &  & 26.4 & 23.6 \\
Camera movement + Subject action & 1,219 &  & 26.7 & 39.6 & 45.8 &  & 22.8 & 23.7 \\
Non-dialogue + Aesthetics & 890 &  & 24.6 & 50.0 & 46.4 &  & 20.2 & 20.0 \\
Non-dialogue + Subject action & 890 &  & 24.6 & 48.7 & 44.3 &  & 21.6 & 19.2 \\
Talking-head + Subject action & 876 &  & 29.3 & 38.9 & 53.8 &  & 32.2 & 25.2 \\
Talking-head + Aesthetics & 868 &  & 29.7 & 38.9 & 53.6 &  & 32.1 & 25.4 \\
Non-dialogue + Camera movement & 825 &  & 24.4 & 48.6 & 46.0 &  & 15.3 & 17.9 \\
Talking-head + Camera movement & 813 &  & 29.3 & 35.3 & 54.5 &  & 30.8 & 26.6 \\
Product demo + Aesthetics & 650 &  & 24.4 &  & 51.2 &  & 30.3 & 33.3 \\
Product demo + Subject action & 628 &  & 23.7 &  & 47.4 &  & 32.5 & 36.1 \\
Non-photoreal + Aesthetics & 617 &  & 21.6 &  & 46.5 &  & 18.1 & 13.5 \\
Product demo + Camera movement & 614 &  & 23.0 &  & 51.3 &  & 29.4 & 33.3 \\
Anchor bridging + Camera movement & 596 &  & 26.0 &  &  &  &  &  \\
Anchor bridging + Aesthetics & 596 &  & 27.2 &  &  &  &  &  \\
Non-photoreal + Subject action & 584 &  & 22.0 &  & 39.1 &  & 20.0 & 14.9 \\
Anchor bridging + Subject action & 581 &  & 27.4 &  &  &  &  &  \\
Non-photoreal + Camera movement & 575 &  & 20.9 &  & 45.7 &  & 20.3 & 12.9 \\
Talking-head + Non-dialogue & 523 &  & 24.0 &  & 52.0 &  & 23.2 & 20.7 \\
Non-dialogue + Non-photoreal & 435 &  & 22.7 &  & 42.1 &  & 9.6 & 12.5 \\
Anchor bridging + Talking-head & 420 &  & 30.5 &  &  &  &  &  \\
Ambient static + Aesthetics & 415 &  & 23.6 &  & 46.8 &  & 10.7 & 21.6 \\
Talking-head + Product demo & 412 &  & 26.0 &  & 58.7 &  & 33.3 & 39.7 \\
Ambient static + Camera movement & 405 &  & 23.7 &  & 45.7 &  & 10.7 & 21.6 \\
Non-dialogue + Product demo & 399 &  & 22.9 &  & 52.7 &  & 30.0 & 29.1 \\
Ambient static + Subject action & 381 &  & 25.0 &  & 39.2 &  & 12.7 & 20.8 \\
Anchor bridging + Non-dialogue & 361 &  & 24.1 &  &  &  &  &  \\
Product demo + Non-photoreal & 345 &  & 18.5 &  & 45.5 &  & 35.0 & 20.6 \\
Talking-head + Non-photoreal & 322 &  & 20.9 &  & 43.9 &  & 26.8 & 14.6 \\
Non-dialogue + Ambient static & 304 &  & 20.4 &  & 40.8 &  & 9.3 & 10.5 \\
Anchor bridging + Product demo & 301 &  & 24.3 &  &  &  &  &  \\
Anchor bridging + Non-photoreal & 242 &  & 20.7 &  &  &  &  &  \\
Non-photoreal + Ambient static & 190 &  & 18.8 &  & 38.5 &  & 11.8 &  \\
Talking-head + Ambient static & 182 &  & 27.0 &  & 50.0 &  &  & 22.9 \\
Anchor bridging + Ambient static & 164 &  & 19.5 &  &  &  &  &  \\
Product demo + Ambient static & 111 &  & 19.8 &  &  &  &  &  \\
Skeleton replication + Camera movement & 79 &  & 13.9 &  &  &  &  &  \\
Skeleton replication + Subject action & 72 &  & 13.9 &  &  &  &  &  \\
Skeleton replication + Aesthetics & 72 &  & 15.3 &  &  &  &  &  \\
Skeleton replication + Anchor bridging & 66 &  & 13.6 &  &  &  &  &  \\
Pixel editing + Camera movement & 57 &  & 8.8 &  &  &  &  &  \\
Pixel editing + Anchor bridging & 48 &  & 4.2 &  &  &  &  &  \\
Pixel editing + Subject action & 44 &  & 6.8 &  &  &  &  &  \\
Pixel editing + Aesthetics & 41 &  & 12.2 &  &  &  &  &  \\
Pixel editing + Skeleton replication & 41 &  & 12.2 &  &  &  &  &  \\
\midrule
\multicolumn{9}{@{}l}{\itshape More than ten reference assets, 15\,s or less}\\*
Anchor bridging + Aesthetics & 627 &  &  &  & 20.7 &  &  & 14.8 \\
Anchor bridging + Subject action & 624 &  &  &  & 21.0 &  &  & 14.4 \\
Subject action + Aesthetics & 615 &  &  &  & 21.3 &  &  & 14.8 \\
Anchor bridging + Camera movement & 576 &  &  &  & 20.8 &  &  & 14.0 \\
Camera movement + Aesthetics & 559 &  &  &  & 20.2 &  &  & 14.2 \\
Camera movement + Subject action & 558 &  &  &  & 20.5 &  &  & 13.7 \\
Anchor bridging + Non-dialogue & 490 &  &  &  & 19.9 &  &  & 10.0 \\
Non-dialogue + Aesthetics & 484 &  &  &  & 20.2 &  &  & 10.8 \\
Non-dialogue + Subject action & 483 &  &  &  & 20.4 &  &  & 10.8 \\
Anchor bridging + Talking-head & 482 &  &  &  & 21.6 &  &  & 16.6 \\
Talking-head + Subject action & 475 &  &  &  & 21.3 &  &  & 16.9 \\
Talking-head + Aesthetics & 467 &  &  &  & 21.4 &  &  & 17.0 \\
Non-dialogue + Camera movement & 454 &  &  &  & 19.5 &  &  & 9.3 \\
Talking-head + Camera movement & 421 &  &  &  & 20.4 &  &  & 16.2 \\
Talking-head + Non-dialogue & 357 &  &  &  & 19.9 &  &  & 11.6 \\
Anchor bridging + Product demo & 295 &  &  &  & 34.0 &  &  & 18.7 \\
Product demo + Subject action & 284 &  &  &  & 35.5 &  &  & 18.8 \\
Product demo + Aesthetics & 284 &  &  &  & 34.7 &  &  & 19.0 \\
Product demo + Camera movement & 243 &  &  &  & 34.1 &  &  & 17.8 \\
Talking-head + Product demo & 208 &  &  &  & 36.1 &  &  & 23.5 \\
Anchor bridging + Non-photoreal & 207 &  &  &  & 12.7 &  &  & 10.2 \\
Non-photoreal + Aesthetics & 203 &  &  &  & 12.7 &  &  & 10.5 \\
Non-photoreal + Subject action & 195 &  &  &  & 13.3 &  &  & 10.0 \\
Non-photoreal + Camera movement & 188 &  &  &  & 12.0 &  &  & 9.7 \\
Anchor bridging + Ambient static & 170 &  &  &  & 25.4 &  &  & 8.7 \\
Ambient static + Aesthetics & 167 &  &  &  & 25.4 &  &  & 9.0 \\
Non-dialogue + Non-photoreal & 166 &  &  &  & 15.2 &  &  & 6.0 \\
Ambient static + Subject action & 163 &  &  &  & 26.2 &  &  & 8.2 \\
Ambient static + Camera movement & 163 &  &  &  & 26.9 &  &  & 9.4 \\
Non-dialogue + Product demo & 162 &  &  &  & 35.7 &  &  & 14.1 \\
Non-dialogue + Ambient static & 152 &  &  &  & 23.7 &  &  & 7.5 \\
Talking-head + Non-photoreal & 129 &  &  &  & 10.6 &  &  & 12.2 \\
Talking-head + Ambient static & 112 &  &  &  & 20.0 &  &  & 7.5 \\
Non-photoreal + Ambient static & 60 &  &  &  &  &  &  & 8.3 \\
Product demo + Non-photoreal & 48 &  &  &  &  &  &  & 14.6 \\
Product demo + Ambient static & 37 &  &  &  &  &  &  & 13.5 \\
\midrule
\multicolumn{9}{@{}l}{\itshape More than ten reference assets, more than 15\,s}\\*
Anchor bridging + Subject action & 938 &  &  & 16.1 & 24.2 &  & 25.0 & 11.9 \\
Anchor bridging + Aesthetics & 891 &  &  & 16.7 & 24.4 &  & 21.2 & 12.2 \\
Subject action + Aesthetics & 885 &  &  & 16.7 & 24.5 &  & 21.2 & 11.9 \\
Anchor bridging + Camera movement & 850 &  &  & 16.7 & 23.7 &  & 27.3 & 10.8 \\
Camera movement + Subject action & 837 &  &  & 16.7 & 23.9 &  & 27.3 & 10.1 \\
Anchor bridging + Talking-head & 834 &  &  &  & 25.7 &  & 25.0 & 12.2 \\
Talking-head + Subject action & 829 &  &  &  & 25.9 &  & 25.0 & 12.0 \\
Camera movement + Aesthetics & 790 &  &  &  & 24.1 &  & 23.3 & 10.4 \\
Talking-head + Aesthetics & 786 &  &  &  & 26.1 &  & 21.2 & 12.3 \\
Talking-head + Camera movement & 743 &  &  &  & 25.4 &  & 27.3 & 10.3 \\
Anchor bridging + Non-dialogue & 722 &  &  &  & 24.9 &  & 18.8 & 10.3 \\
Non-dialogue + Subject action & 711 &  &  &  & 25.1 &  & 18.8 & 9.7 \\
Non-dialogue + Aesthetics & 677 &  &  &  & 25.3 &  & 19.4 & 10.3 \\
Talking-head + Non-dialogue & 666 &  &  &  & 25.6 &  & 18.8 & 10.3 \\
Non-dialogue + Camera movement & 623 &  &  &  & 24.8 &  &  & 10.2 \\
Anchor bridging + Product demo & 423 &  &  &  & 25.6 &  &  & 15.0 \\
Product demo + Subject action & 415 &  &  &  & 25.8 &  &  & 15.0 \\
Product demo + Aesthetics & 397 &  &  &  & 25.3 &  &  & 14.4 \\
Product demo + Camera movement & 368 &  &  &  & 25.3 &  &  & 11.5 \\
Talking-head + Product demo & 362 &  &  &  & 30.6 &  &  & 14.9 \\
Anchor bridging + Non-photoreal & 328 &  &  &  & 20.9 &  &  & 9.4 \\
Non-photoreal + Subject action & 323 &  &  &  & 21.3 &  &  & 8.3 \\
Non-photoreal + Aesthetics & 314 &  &  &  & 21.0 &  &  & 8.9 \\
Non-photoreal + Camera movement & 309 &  &  &  & 20.8 &  &  & 9.7 \\
Non-dialogue + Non-photoreal & 296 &  &  &  & 21.4 &  &  & 8.6 \\
Talking-head + Non-photoreal & 291 &  &  &  & 20.6 &  &  & 9.0 \\
Non-dialogue + Product demo & 251 &  &  &  & 29.4 &  &  & 11.3 \\
Anchor bridging + Ambient static & 228 &  &  &  & 19.0 &  &  & 6.2 \\
Ambient static + Subject action & 228 &  &  &  & 19.0 &  &  & 6.2 \\
Ambient static + Aesthetics & 228 &  &  &  & 19.0 &  &  & 6.2 \\
Ambient static + Camera movement & 224 &  &  &  & 19.4 &  &  & 6.3 \\
Non-dialogue + Ambient static & 212 &  &  &  & 19.1 &  &  & 6.8 \\
Talking-head + Ambient static & 208 &  &  &  & 16.9 &  &  & 6.7 \\
Non-photoreal + Ambient static & 140 &  &  &  & 17.2 &  &  & 9.2 \\
Product demo + Non-photoreal & 102 &  &  &  & 26.5 &  &  & 13.2 \\
Product demo + Ambient static & 74 &  &  &  & 16.7 &  &  & 2.3 \\
Skeleton replication + Anchor bridging & 31 &  &  &  & 12.9 &  &  &  \\
Skeleton replication + Camera movement & 31 &  &  &  & 12.9 &  &  &  \\
\midrule
\end{longtable}

}

\end{document}